\documentclass[sigconf]{acmart}

\AtBeginDocument{%
  }

\copyrightyear{2027}
\acmYear{2027}
\setcopyright{cc}
\setcctype{by}
\acmConference[KDD '27]{Proceedings of the 33rd ACM SIGKDD Conference on Knowledge Discovery and Data Mining V.1}{August 01--05, 2027}{San Jose, CA, USA}
\acmBooktitle{Proceedings of the 33rd ACM SIGKDD Conference on Knowledge Discovery and Data Mining V.1 (KDD '27), August 01--05, 2027, San Jose, CA, USA}
\acmDOI{10.1145/3862868.3871298}
\acmISBN{979-8-4007-3134-1/2027/08}

\usepackage{bm}
\usepackage{enumitem}
\usepackage{multirow}
\usepackage{subcaption}
\usepackage{colortbl}
\usepackage{rotating}
\usepackage{wrapfig}
\usepackage{stfloats}

\begin{document}

\title{Towards Foundation Search Models for Routing Problems: 
\texorpdfstring{\\}{ }A Constraint-Handling Perspective}

\author{Jiayuan Ding}
\authornote{Both authors contributed equally to this research.}
\email{20231018877@mail.scut.edu.cn}
\orcid{0009-0008-8652-1574}
\affiliation{%
  \institution{South China University of Technology}
  \city{Guangzhou}
  \country{China}
}

\author{Jieyi Bi}
\authornotemark[1]
\email{jieyi001@e.ntu.edu.sg}
\orcid{0000-0001-9480-3434}
\affiliation{%
  \institution{Nanyang Technological University}
  \city{Singapore}
  \country{Singapore}
}

\author{Yining Ma}
\authornote{Yining Ma and Yue-Jiao Gong are the corresponding authors.}
\email{yiningma@mit.edu}
\orcid{0000-0002-6639-8547}
\affiliation{%
  \institution{Massachusetts Institute of Technology}
  \city{Cambridge}
  \state{MA}
  \country{USA}
}

\author{Zhiguang Cao}
\email{zhiguangcao@outlook.com}
\orcid{0000-0002-4499-759X}
\affiliation{%
  \institution{Singapore Management University}
  \city{Singapore}
  \country{Singapore}
}

\author{Yue-Jiao Gong}
\authornotemark[2]
\email{gongyuejiao@gmail.com}
\orcid{0000-0002-5648-1160}
\affiliation{%
  \institution{South China University of Technology}
  \city{Guangzhou}
  \country{China}
}

\renewcommand{\shortauthors}{Jiayuan Ding, Jieyi Bi, Yining Ma, Zhiguang Cao, and Yue-Jiao Gong}

\begin{abstract}
Recent advances toward foundation models for Vehicle Routing Problems (VRPs) predominantly focus on constructive methods, often overlooking the superior optimality of iterative search backed by decades of heuristic wisdom. While Learning-to-Search (L2S) offers a powerful alternative, its extension to multi-task routing is severely impeded by an inability to handle complex, heterogeneous constraints. 
To overcome this limitation, we propose a constraint-handling framework that systematically enhances the L2S paradigm across three perspectives. First, to restructure the \textbf{search space}, we introduce an adaptive \textit{dimensionless near-feasible region} to safely guide exploration across an unmasked landscape. Second, to ensure \textbf{search operator} controllability, we introduce a \textit{granular remove-and-reinsert operator} to prevent cascading constraint violations. Finally, to advance \textbf{representation}, we shift the policy from reactive to foresighted by equipping it with \textit{active constraint-impact awareness}, utilizing analytic lookahead features to proactively anticipate the outcomes of candidate moves before execution. Together, these designs enhance the constraint handling of single-task L2S, unlocking its potential as a unified multi-task solver. 
We validate our framework on the highly complex OVRPBLTW (Open-route VRP with capacity, backhaul, duration, time-window constraints) before scaling it to MT-L2S, the \textit{first} L2S-based multi-task solver. Evaluated across 16 diverse VRP variants, MT-L2S consistently outperforms state-of-the-art classical and neural baselines in solution quality. Our work establishes a concrete step toward foundational search models for Neural Combinatorial Optimization.
{The source code is publicly available at \url{https://github.com/MetaEvo/MT-L2S}.}
\end{abstract}




\maketitle

\newcommand\kddavailabilityurl{https://doi.org/10.5281/zenodo.25417031}

\ifdefempty{\kddavailabilityurl}{}{
\begingroup\small\noindent\raggedright\textbf{Resource Availability:}\\
The source code of this paper is publicly available at \url{https://github.com/MetaEvo/MT-L2S} and archived at \url{https://doi.org/10.5281/zenodo.25417031}.
\endgroup
}

\section{Introduction}

While recent advances in Neural Combinatorial Optimization (NCO) have successfully introduced multi-task solvers for diverse Vehicle Routing Problems (VRPs)~\cite{zhou2024mvmoe, berto2025routefinder, pan2025moses}, these neural solvers remain confined to constructive paradigms. Historically, classical search-based heuristics~\cite{helsgaun2017lkh3, vidal2012hga} often outperform constructive methods. Leveraging this powerful inductive bias, Learning-to-Search (L2S) methods~\cite{ma2023neuopt, ma2021dact} have emerged as a promising alternative. Yet, scaling L2S into a multi-task solver is severely impeded by the inability to handle  complex, heterogeneous constraints inherent in multi-task settings. This motivates our fundamental question: \textit{Can we enhance the constraint-handling capabilities of L2S solvers to establish them as multi-task foundation models?}

Prevailing NCO methods typically handle VRP constraints via three schemes: \textit{feasibility masking} to prune invalid actions at each decision step~\cite{kwon2020pomo,ma2021dact}, \textit{feasibility awareness} via constraint-related features or rewards~\cite{ma2023neuopt,zhou2024mvmoe,tang2022softvrp,bi2024complexvrp}, or \textit{feasibility refinement} to explicitly repair infeasible solutions~\cite{bi2026towards}. However, these schemes are overwhelmingly designed for constructive paradigms, leaving constraint handling in L2S underexplored. Existing L2S models are largely restricted to simple variants and rely heavily on exact feasibility masking, which becomes computationally intractable and overly restrictive under multiple coupled constraints. While NeuOpt~\cite{ma2023neuopt} attempted to bypass this limitation via feasibility awareness, it remains strictly confined to the Capacitated VRP (CVRP), lacking the systematic mechanisms required to navigate the intricate solution spaces of complex constrained VRPs.

To break this bottleneck and establish L2S as a unified multi-task solver, we propose a constraint-handling framework that systematically enhances the L2S paradigm from three perspectives. First, from the perspective of \textbf{search space}, existing feasibility masking often fragments the constrained search space into isolated islands, trapping the local search. To restore global connectivity, prior works like NeuOpt~\cite{ma2023neuopt} explore an \textit{unmasked search landscape} tethered to a near-feasible region via a reward signal tied to a fixed violation threshold. However, this strategy is limited to simple VRPs and struggles to generalize to complex multi-constraint VRPs. To resolve this, we propose an \textit{adaptive dimensionless near-feasible region}. By normalizing heterogeneous constraint violations into comparable node counts, this mechanism offers a bonus reward signal to safely guide exploration. Second, navigating this open space exposes new challenges for the \textbf{search operator}. While powerful, classical coarse operators (e.g., $k$-opt) often trigger cascading violations that rapidly push solutions beyond near-feasible boundaries. To ensure search controllability, we discard such disruptive perturbations and instead adopt a \textit{granular remove-and-reinsert operator}. Finally, executing this granular operator within an unmasked search space demands a foresighted \textbf{representation}; otherwise, the solver is reduced to blind trial-and-error. To close the loop, we shift the L2S state representation from ``reacting to violations'' to ``foreseeing impacts'' by equipping the policy with \textit{active constraint-impact awareness}. Through analytic lookahead features, the solver proactively anticipates the feasibility and objective impacts of candidate moves before execution. By synergizing these designs across the search space, operators, and model representation, our framework equips L2S to handle intricate constraints across diverse VRPs.

Our main contributions are summarized as follows. 
\textit{Conceptually}, we identify that the inability to handle complex, heterogeneous constraints is the fundamental bottleneck preventing the scaling of L2S methods into multi-task foundation models. 
\textit{Methodologically}, we propose a constraint-handling framework that systematically enhances the L2S paradigm across three perspectives: (i) the \textbf{search space}, by guiding the policy exploration on an unmasked landscape via an \textit{adaptive dimensionless near-feasible region}; (ii) the \textbf{search operator}, by adopting a \textit{granular remove-and-reinsert operator} to prevent cascading violations; and (iii) the \textbf{model representation}, by equipping the policy with \textit{active constraint-impact awareness} to proactively anticipate the feasibility and objective impacts of candidate moves before execution. 
\textit{Empirically}, we validate these designs on the representative complex OVRPBLTW (incorporating capacity, backhaul, duration, time-window, and open-route constraints) before scaling them to MT-L2S, which, to the best of our knowledge, is the \textit{first} L2S-based multi-task foundation solver. Evaluated across 16 diverse VRP variants, MT-L2S consistently outperforms state-of-the-art neural and classical baselines.

\section{Related Works}

\subsection{Learning-based Routing Solvers}

\textbf{Learning-to-construct Solvers.}
Neural solvers model VRPs as sequential decision making problems, pioneered by Pointer Networks~\cite{vinyals2015pointer}, which directly output permutation-structured solutions as a data-driven alternative to handcrafted heuristics. To circumvent the scarcity of high-quality labels for large-scale instances, \citeauthor{nazari2018rl_vrp}~\cite{nazari2018rl_vrp} adopted reinforcement learning (RL) for VRP, enabling training from interaction-based rewards without optimal tours. Subsequently, the Attention Model (AM)~\cite{kool2019attention} replaced recurrent structures with Transformers, establishing the dominant constructive backbone in NCO due to its improved scalability and solution quality. POMO~\cite{kwon2020pomo} further refined this framework with a multiple-optima training strategy and shared baseline, enhancing RL stability and inference robustness. Numerous Transformer-based methods have since emerged~\cite{Xin2021MDAM,Kim2022SymNCO,Hottung2024PolyNet,Xin2021StepWise,Luo2023HeavyDecoder,Hottung2022EAS}.

\addvspace{4.5pt} \noindent\textbf{Learning-to-search Solvers.}
In contrast to constructive solvers, Learning-to-Search (L2S) methods iteratively refine complete solutions under neural guidance. Early works like NeuRewriter~\cite{chen2019neurerewriter} demonstrated that local modifications could be learned end-to-end, inspiring the first VRP-specific L2S method by \citeauthor{lu2020l2i}~\cite{lu2020l2i}. Subsequent research expanded this paradigm by learning classical local search operators, such as 2-opt~\cite{costa2020learning2opt} and destroy‑and‑repair~\cite{hottung2020nlns}. More advanced models like DACT~\cite{ma2021dact} leveraged Transformer architectures to encode global context, while hybrid methods such as NeuroLKH~\cite{xin2021neurolkh} demonstrated that neural scoring can effectively augment strong heuristics. Recent efforts have further enhanced neighborhood expressiveness, with N2S~\cite{ma2022n2s} introducing adaptive selection for pickup-and-delivery problems and NeuOpt~\cite{ma2023neuopt} proposing flexible $k$-opt operators that navigate infeasible regions. Despite these advances, L2S methods remain largely restricted to simple problems like TSP and CVRP, leaving the application of L2S methods to complex constrained VRPs as an open challenge.

\addvspace{4.5pt} \noindent\textbf{Towards Foundation Solvers.}  
Recent advances in NCO have expanded toward foundation models that tackle diverse VRP variants within a single network.
From a training perspective, \citeauthor{wang2023efficient}~\cite{wang2023efficient} introduced loss decomposition and bandit-based sampling to stabilize multi-task training. \citeauthor{liu2024multi}~\cite{liu2024multi} addressed problem representation through attribute composition, showing that shared latent structures facilitate cross-variant zero-shot generalization.
Building on this, architectural designs aim to balance shared representations with variant-specific patterns, pioneered by MVMoE~\cite{zhou2024mvmoe} via a mixture-of-experts architecture.
Recent works further adopt modular, efficient adaptation mechanisms: RouteFinder~\cite{berto2025routefinder} uses lightweight adapters for cross-variant transfer; CaDA~\cite{li2024cada} injects constraint prompts for generalization; and MOSES~\cite{pan2025moses} leverages LoRA experts for policy reuse.
Despite this progress, predominantly in constructive solvers, effective constraint handling remains essential: without the capability to navigate complex feasibility landscapes, a single-task L2S model struggles to extend reliably to the diverse constraints intrinsic to multi-task settings.

\subsection{Constraint Handling}

To tackle the complex constraints inherent in real-world VRPs, learning-based solvers have evolved through three distinct paradigms: feasibility masking, feasibility awareness, and feasibility refinement. \textit{Feasibility masking} strictly filters invalid actions; however, for tightly constrained variants like TSPTW, computing exact masks is notoriously NP-hard~\cite{bi2026towards}, making it intractable. Consequently, research has shifted toward \textit{feasibility awareness}, treating feasibility as a soft objective or learned signal. For instance, MUSLA~\cite{chen2024lookingahead} introduce lookahead features, while PIP~\cite{bi2024complexvrp} utilize Lagrangian-informed auxiliary decoders to proactively prevent infeasibility, an approach further augmented by lazy backtracking in LMask~\cite{li2025lmask}. When proactive awareness fails, \textit{feasibility refinement} methods like CaR~\cite{bi2026towards} explicitly repair violations post-hoc.
Crucially, these advances remain almost entirely confined to constructive solvers. Constraint handling in L2S is severely underexplored. Most existing L2S methods rely on hard masking, which severely restricts state-space exploration when navigating multiple coupled constraints with expressive operators. While NeuOpt~\cite{ma2023neuopt} introduces feasibility awareness to L2S, its application remains limited to the simplistic CVRP. This glaring gap motivates our systematic constraint-handling framework for multi-task L2S, which we rigorously evaluate against masking baselines on the heavily constrained OVRPBLTW.

\begin{figure*}[htbp]
  \centering
  \includegraphics[width=0.99\linewidth]{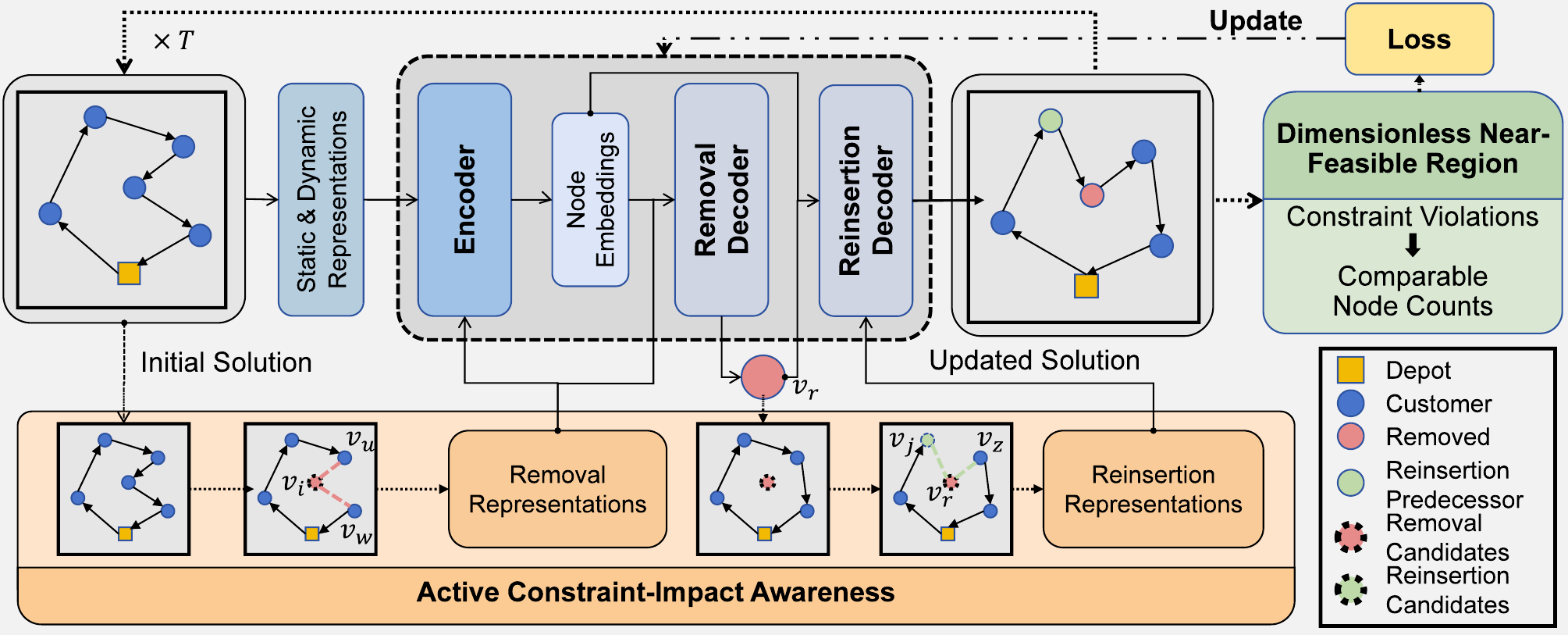}
  \caption{Overall architecture of the proposed unified L2S framework. The model iteratively refines an initial solution via an encoder together with removal and reinsertion decoders, guided by \emph{Active Constraint-Impact Awareness}, the \emph{Granular Remove-and-Reinsert Operator}, and the \emph{Dimensionless Near-Feasible Region}. For clarity, the trajectory representation is omitted.}
  \Description{Flowchart of the unified L2S framework. Across the top, an initial routing solution is encoded into static and dynamic representations and processed by an encoder, removal decoder, and reinsertion decoder to produce an updated solution over T iterations. Along the bottom, the Active Constraint-Impact Awareness module computes removal and reinsertion representations from candidate nodes and feeds them into the encoder and decoders. On the right, the Dimensionless Near-Feasible Region converts constraint violations into comparable node counts to compute a training loss that updates the model. A bottom-right legend defines symbols for depot, customer, removed, reinsertion predecessor, and candidate nodes.}
  \label{fig:algo}
\end{figure*}

\section{Preliminaries}
\label{Preliminaries}

\subsection{Problem Definition}

We study a family of Vehicle Routing Problem (VRP) variants obtained by activating subsets of routing attributes: capacity (C), backhaul (B), time windows (TW), duration limits (L), and the open-route setting (O), following recent multi-task VRP solvers~\cite{zhou2024mvmoe, berto2025routefinder, li2024cada}. Capacity is included in every variant, while the remaining attributes can be activated independently.

 \addvspace{4.5pt} \noindent\textbf{General Definition.} A VRP instance is defined on a complete graph $\mathcal{G}=\{\mathcal{V},\mathcal{E}\}$, where $\mathcal{V}$ is the node set and $\mathcal{E}$ is the edge set between each two nodes. 
We denote the solution as $\bm{\tau}=\{\tau_k\}_{k=1}^{K}$, where $\tau_k=(\tau_{k,1},\ldots,\tau_{k,L_k})$ represents the sequence of visited nodes for the $k$-th vehicle and $\tau_{k,\ell}$ is the node at its $\ell$-th visiting
position. The objective is to minimize the total travel cost in Euclidean space $\mathcal{L}(\bm{\tau})=\sum_{k=1}^{K}\sum_{\ell=1}^{L_k-1}d_{\tau_{k,\ell},\tau_{k,\ell+1}}${, where $d_{\tau_{k,\ell},\tau_{k,\ell+1}}$ denotes the distance from node $\tau_{k,\ell}$ to its successor $\tau_{k,\ell+1}$}. Following~\cite{berto2025routefinder}, we consider CVRP as the base formulation and derive different VRP variants by introducing additional constraints. In CVRP, each customer has a non-negative demand $\delta_i$ and each vehicle has capacity $C$, requiring every route to satisfy $\sum_{\ell=1}^{L_k}\delta_{\tau_{k,\ell}}\le C$. For model inputs and constraint-impact computation, we use the normalized signed demand $\hat{\delta}_i=\delta_i/C$, so that the normalized vehicle capacity is $1$.

\addvspace{4.5pt} \noindent\textbf{Additional Constraints.}
Several orthogonal constraints can independently extend the CVRP formulation. The \textit{Open-route} constraint relaxes the requirement for vehicles to return to the depot. The \textit{Backhaul} constraint mandates that linehaul customers ($\delta_i>0$) are served before backhaul customers ($\delta_i<0$) on each route. The \textit{Duration limit} caps the total travel cost per route: $\sum_{\ell=1}^{L_k-1}d_{\tau_{k,\ell},\tau_{k,\ell+1}}\le\rho$. The \textit{Time-window} constraint assigns each customer a window $[e_i,l_i]$ and service time $g_i$. During execution, the service start time at the next node is $t_j=\max(t_i+g_i+d_{ij},e_j)$, and feasibility requires $t_j \le l_j$. A solution $\bm{\tau}$ belongs to the feasible space $\mathcal{F}$ only if it satisfies all activated constraints.

\addvspace{4.5pt} \noindent{\textbf{Formal Definition.} 
Let $\mathcal{V}_c=\mathcal{V}\setminus\{0\}$ be partitioned into linehaul $\mathcal{V}^+=\{i\in\mathcal{V}_c:\delta_i>0\}$ and backhaul $\mathcal{V}^-=\{i\in\mathcal{V}_c:\delta_i<0\}$, $x_{ijk}\in\{0,1\}$ indicate whether vehicle $k\in\{1,\dots,K\}$ traverses $(i,j)$, and $\mathrm{pos}(i,\tau_k)$ be the index of $i$ in $\tau_k$. With $t_0=g_0=0$ and sums over $i\neq j\in\mathcal{V}$ unless noted, our most constrained variant, OVRPBLTW, is formulated for all $k$ as:}
\begingroup
\footnotesize
\setlength{\abovedisplayskip}{3pt}
\setlength{\belowdisplayskip}{3pt}
\setlength{\jot}{1.5pt}
\begin{align}
&\min_{\bm{\tau}}\;\sum_{k=1}^{K}\sum_{i,j} d_{ij}x_{ijk} \label{eq:ovrpbltw_obj}\\
\text{s.t.}\;\;
& \sum_{k,i} x_{ijk} = 1,\;\; \sum_{i} x_{ijk} \ge \sum_{i} x_{jik},\;\; \forall j\in\mathcal{V}_c, \tag{Visit/Flow}\\
& \sum_{j\in\mathcal{V}^s} |\delta_j|\sum_{i} x_{ijk} \le C,\;\; \forall s\in\{+,-\}, \tag{Cap.}\\
& \mathrm{pos}(i,\tau_k) < \mathrm{pos}(j,\tau_k),\;\; \forall i\!\in\!\mathcal{V}^+\!,\, j\!\in\!\mathcal{V}^- \text{ on } \tau_k, \tag{Prec.}\\
& \sum_{i,j} d_{ij}x_{ijk} \le \rho, \tag{Dur.}\\
& x_{ijk}=1 \Rightarrow t_j = \max(t_i + g_i + d_{ij}, e_j) \le l_j, \tag{TW}\\
& \sum_{j\in\mathcal{V}_c} x_{0jk} = 1,\;\; \sum_{i} x_{i0k} = 0. \tag{Open}
\end{align}
\endgroup

\addvspace{12pt} \noindent\textbf{Variant Specification.}
For instance generation and environment configuration, we specify each VRP variant using a multi-hot vector $\bm{\mathbb{I}}=[\mathbb{I}^O,\mathbb{I}^B,\mathbb{I}^L,\mathbb{I}^{TW}]\in\{0,1\}^4$, where each entry indicates whether the corresponding routing attribute is activated. For example, CVRP is represented as $[0,0,0,0]$, whereas OVRPBLTW is represented as $[1,1,1,1]$. This vector is not directly provided to the policy. Instead, the model distinguishes variants through their constraint-related input features by setting those inactive features to zero.

\subsection{Learning-to-Search Framework}
\label{sec:mdp}

{We build upon the NeuOpt-GIRE~\cite{ma2023neuopt} backbone. Formally, iterative search is modeled as} a Markov Decision Process (MDP) $\mathcal{M}=\{\mathcal{S},\mathcal{A},\mathcal{T},\mathcal{R},\gamma\}$. Starting from an initial feasible solution {$\bm{\tau}^{(0)}\in \mathcal{F}$}, a neural policy $\pi_{\theta}$ iteratively applies local search to generate solutions, returning the lowest-cost feasible solution visited up to iteration $t$:
\[
\bm{\tau}_{\mathrm{bf}}^{(t)}
\in
{\arg\min}_{\bm{\tau}\in
  \{\bm{\tau}^{(s)}:0\le s\le t\}\cap\mathcal{F}}
\mathcal{L}(\bm{\tau}).
\]

 \addvspace{4.5pt} \noindent\textbf{State \texorpdfstring{$\mathcal{S}$}{S}.}
{The state $s^{(t)} = (\mathcal{G}, \bm{\tau}^{(t-1)}, \mathcal{H}^{(t)})$ at iteration $t$ integrates: 1) the static problem instance $\mathcal{G}$ containing node coordinates and constraint features; 2) the current solution $\bm{\tau}^{(t-1)}$ with its sequential and constraint violation information; and 3) a dynamic context $\mathcal{H}^{(t)}$ tracking the historical feasibility of recent searched $\kappa$ solutions.}

 \addvspace{4.5pt} \noindent\textbf{Action \texorpdfstring{$\mathcal{A}$}{A}.}
An action $a^{(t)}=\{v_i,v_j\}$ at iteration $t$ represents removing node $v_i$ from the current solution $\bm{\tau}^{(t-1)}$ and reinserting $v_i$ after $v_j$, derived from our parameterized policy $\pi_\theta(a^{(t)}\!\mid\!s^{(t)})$.

 \addvspace{4.5pt} \noindent\textbf{Transition \texorpdfstring{$\mathcal{T}$}{T}.}
Given $(s^{(t)},a^{(t)})$, the environment deterministically transitions into new solution $\bm{\tau}^{(t)}=\mathcal{T}(\bm{\tau}^{(t-1)},a^{(t)})$. 
We allow infeasible intermediate solutions to enable traversal across restricted boundaries and escape isolated local optima before converging on high-quality feasible states, as shown in Figure~\ref{fig:soft_infeasible}.

 \addvspace{4.5pt} \noindent\textbf{Reward \texorpdfstring{$\mathcal{R}$}{R}.}
To guide exploration across feasible and infeasible spaces, we adopt the shaped reward from NeuOpt~\cite{ma2023neuopt}: $r^{(t)} = r_{\mathrm{bf}}^{(t)} + \alpha r_{\mathrm{reg}}^{(t)} + \beta r_{\mathrm{nf}}^{(t)}$. Here, $r_{\mathrm{reg}}^{(t)}$ penalizes search stagnation within either the feasible {($\mathcal{F}$)} or infeasible {($\mathcal{U}$)} region {via $r_{\mathrm{reg}}^{(t)} = -\mathbb{E}[r_{\mathrm{bf}}^{(t)}]\bigl(H[P_t(\mathcal{U}\!\mid\!\mathcal{U})] + H[P_t(\mathcal{F}\!\mid\!\mathcal{F})]\bigr)$, where $P_t(\mathcal{U}\!\mid\!\mathcal{U})$ and $P_t(\mathcal{F}\!\mid\!\mathcal{F})$ are empirical probabilities of remaining in $\mathcal{U}$ or $\mathcal{F}$ over recent transitions and $H[P]=\mathrm{Clip}(1-c_1\log_2[c_2\pi e P(1-P)],0,1)$ (  $\alpha,\beta,c_1,c_2$ are detailed in Appendix~\ref{appendix: hypermeters})}, while $r_{\mathrm{bf}}^{(t)}$ and $r_{\mathrm{nf}}^{(t)}$ reward cost improvements over the historical best feasible ($\bm{\tau}_{\mathrm{bf}}$) and near-feasible ($\bm{\tau}_{\mathrm{nf}}$) solutions, respectively. Formally, we define $r_{x}^{(t)} = \max \left[\mathcal{L}(\bm{\tau}_{x}^{(t-1)}) - \mathcal{L}(\bm{\tau}_{x}^{(t)}), 0 \right]$ for $x \in \{\mathrm{bf}, \mathrm{nf}\}$. NeuOpt triggers this exploration bonus using fixed threshold of constraint violation. Such fixed boundaries severely destabilize multi-task learning, where heterogeneous constraints possess incompatible physical units. To resolve this, MT-L2S redefines the bonus trigger using an adaptive, dimensionless near-feasible region $\Pi_{\mathrm{nf}}$ (Section~\ref{sec:soft_infeasible_region}). The policy optimizes the expected discounted return {$\mathbb{E}_{\pi_\theta}[\sum_{t\ge 0}\gamma^t r^{(t)}]$ with $\gamma<1$.}

\section{Methodology}

{To build a multi-task L2S solver on top of NeuOpt}, we first overcome its inability to handle complex, heterogeneous constraints. We propose a constraint-handling framework that systematically enhances the L2S paradigm across three perspectives: restructuring the \textbf{search space} via an adaptive \textit{dimensionless near-feasible region}, ensuring \textbf{operator} controllability by using a \textit{granular remove-and-reinsert operator}, and advancing \textbf{model representation} by equipping the policy with \textit{active constraint-impact awareness}. The overview of our framework is illustrated in Figure~\ref{fig:algo}. Together, these designs empower L2S to handle intricate constraints and naturally scale into MT-L2S, a unified multi-task solver.

\subsection{Dimensionless Near-Feasible Region}
\label{sec:soft_infeasible_region}

\begin{figure}[b]
  \centering
  \includegraphics[width=0.99\linewidth]{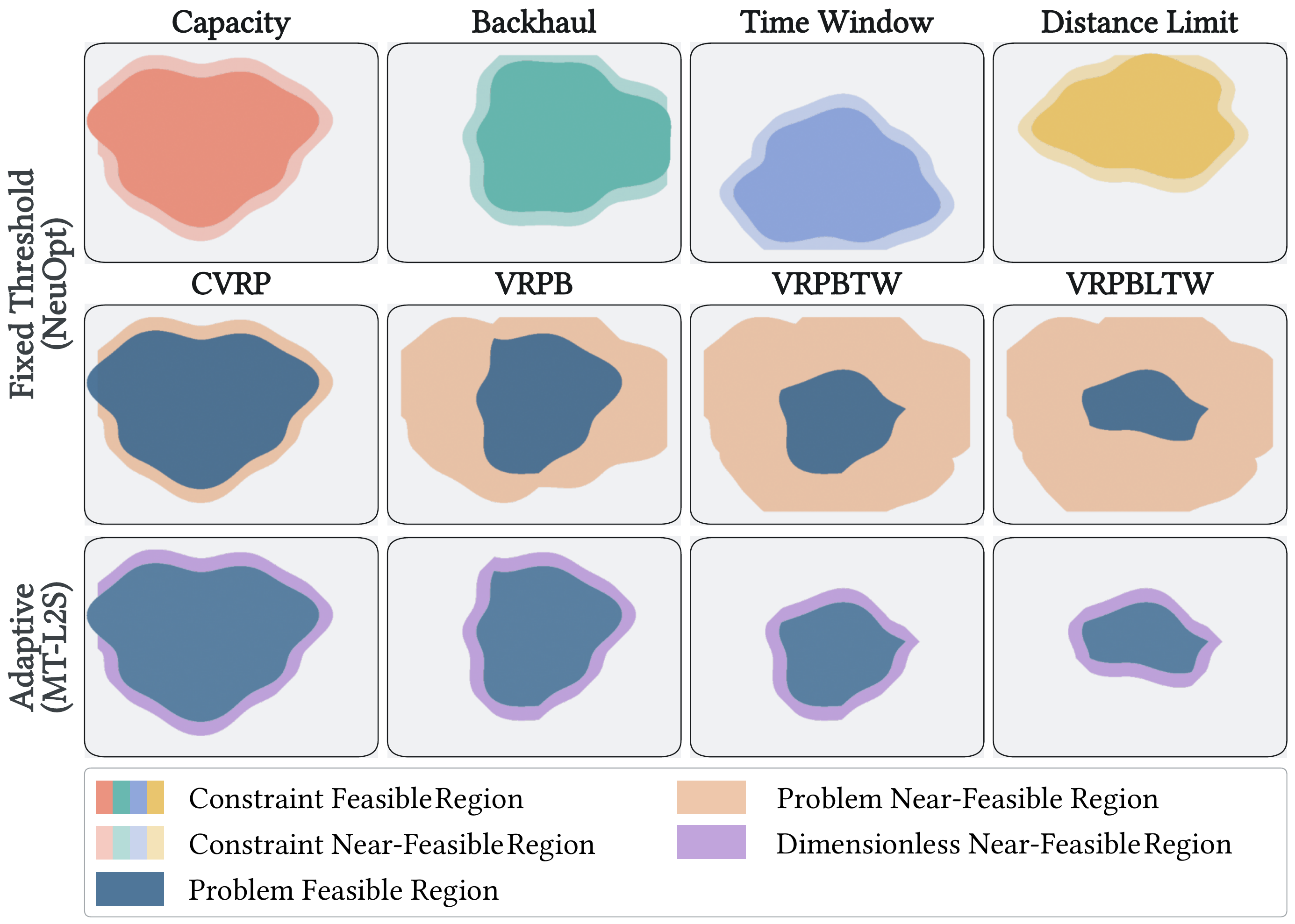}
  \caption{Conceptual illustration of the near-feasible regions induced by the fixed threshold in NeuOpt and our adaptive threshold in MT-L2S across different problem variants.}
  \Description{Conceptual comparison across multiple combinatorial optimization problem variants showing how a fixed near-feasibility threshold in NeuOpt either over-includes infeasible solutions or misses valid near-feasible candidates as constraint scales shift, whereas MT-L2S dynamically adjusts the threshold boundary to match each variant's feasibility landscape.}
  \label{fig:soft_infeasible}
\end{figure}

In constrained VRPs, exact feasibility masking often fragments the solution space into isolated regions, trapping local search. While removing these masks restores global connectivity, it allows the policy to frequently generate solutions that are exceedingly difficult to repair. To tether the search, prior works like NeuOpt apply extra reward bonus on a proposed near-feasible region with a fixed violation threshold (detailed in Appendix~\ref{appendix:neuopt_epsilon}), encouraging exploration near the boundary. However, extending this fixed-threshold method to complex problems struggles under \textit{constraint heterogeneity}: violations arise in incomparable physical units (e.g., kilograms for capacity, seconds for time, meters for duration). As illustrated in Figure~\ref{fig:soft_infeasible}, when multiple constraint types are coupled, this fixed region expands disproportionately and detaches from the actual feasible space. Consequently, the policy wastes computational effort exploring unpromising infeasible solutions rather than identifying high-quality feasible ones. To resolve this, we propose a \emph{Dimensionless Near-Feasible Region (DNFR)}, which sums normalized violations and applies a single dimensionless threshold. Note that this threshold changes where the bonus is awarded, not where the policy may search. To unify violations with different units and scales, we convert each one to a dimensionless \emph{comparable node count}.

 \addvspace{4.5pt} \noindent\textbf{Violation Normalization via Comparable Node Counts.} 
We formalize this normalization by defining a comparable node count $\eta$ for each constraint category. For load-based constraints (capacity and backhaul), we normalize the raw violation magnitude by the instance-specific average demand. Let $\bar{\delta}^+$ and $\bar{\delta}^-$ denote the average linehaul (positive) and backhaul (negative) demands, respectively. The equivalent node counts for total capacity violation $V^C$ and backhaul violation $V^B$ are defined as $\eta^C = V^C / \bar{\delta}^+$ and $\eta^B = (V^B / |\bar{\delta}^-|) + V_{\mathrm{prec}}^B$, where $V_{\mathrm{prec}}^B$ is the discrete count of linehaul-after-backhaul precedence conflicts. Similarly, we normalize the total route duration excess $V^L$ by the average edge cost $\bar{c}$ in the graph, yielding $\eta^L = V^L / \bar{c}$. Finally, because time-window violations are inherently discrete, we directly quantify them as the total number of tardy nodes: $\eta^{\mathrm{TW}} = \sum_{i} \mathbf{1}[t_i > l_i]$.

 \addvspace{4.5pt} \noindent\textbf{Dimensionless Near-Feasible Region.} 
Unlike NeuOpt, which calibrates a fixed, separate threshold for each constraint, our dimensionless boundary is dynamically adaptive to both the active constraints and the instance size. The resulting near-feasible region, which determines bonus eligibility, is defined as:
\begin{equation}
\Pi_{\mathrm{nf}} = \left\{\bm{\tau} : 0 < \sum_{a\in\mathcal{A}} \eta^a(\bm{\tau}) \leq \zeta N \right\},
\end{equation}
where $N$ is the total number of customers, $\mathcal{A}$ is the set of active constraints, $\eta^a(\bm{\tau})$ is the comparable node count for constraint $a$, and the dimensionless hyperparameter $\zeta$ sets the tolerated violation ratio. By definition, strictly feasible solutions yield zero violation and thus fall outside $\Pi_{\mathrm{nf}}$. During search, near-feasible solutions within $\Pi_{\mathrm{nf}}$ are explicitly incentivized via the search bonus. Conversely, severely infeasible states beyond this threshold remain reachable but receive no such reward. This dimensionless mechanism elegantly generalizes to arbitrary combinations of heterogeneous constraints while intrinsically scaling with instance size.

\subsection{Granular Remove-and-Reinsert Operator}
\label{sec:removal_insertion_operator}

Although the dimensionless near-feasible region safely guides exploration across the unmasked search space, effectively navigating within this unmasked landscape demands carefully controlled state transitions. {While powerful, classical coarse operators (e.g., $k$-opt) modify multiple route segments simultaneously, triggering cascading constraint violations that severely destabilize the search trajectory.} To ensure search controllability, we introduce a \emph{granular remove-and-reinsert (R\&R) operator} that confines the operator scope to a single node, thereby yielding predictable constraint impacts. Figure~\ref{fig:algo} illustrates how our policy network encodes the incumbent state and decodes these localized removal and reinsertion actions.

 \addvspace{4.5pt} \noindent\textbf{Constraint-aware State Encoding.}
Our policy first encodes the current solution into contextual node embeddings via a Transformer. Each customer is initialized with static attributes (coordinates, normalized backhaul or linehaul demand, open-route flag, and time window) alongside dynamic state features characterizing the current routes. To model the route topology, we employ the pairwise positional encoding $E^{\mathrm{pos}}$ following \cite{ma2023neuopt}. We then compute a layer-specific positional bias matrix $B_{\ell}$ for each $\ell$-th encoder layer: $B_{\ell} = \langle W_{q,\ell}^{\mathrm{pos}}E^{\mathrm{pos}},W_{k,\ell}^{\mathrm{pos}}E^{\mathrm{pos}}\rangle$, where $W_{q,\ell}^{\mathrm{pos}}$ and $W_{k,\ell}^{\mathrm{pos}}$ are learnable linear projections. Rather than introducing an additional fusion Multilayer Perceptron (MLP) as in NeuOpt, we directly inject this matrix into the Scaled Dot-Product Attention (SDPA) as a bias term:
\begin{equation}
\mathrm{Attn}(Q_{\ell},K_{\ell},V_{\ell}) = \mathrm{softmax} \left( \frac{Q_{\ell}K_{\ell}^{\top}}{\sqrt{d_k}} + B_{\ell} \right)V_{\ell},
\end{equation}
where $Q_{\ell}$, $K_{\ell}$, and $V_{\ell}$ denote the query, key, and value representations of the $\ell$-th layer, respectively. This formulation preserves the topological inductive bias while bypassing redundant fusion modules, enabling the encoder to leverage highly optimized SDPA implementations. The encoder ultimately outputs node embeddings $\{\bm{h}_i\}$, which are subsequently fed to the decoders.

 \addvspace{4.5pt} \noindent\textbf{Removal and Reinsertion Decoding.} {Given the node embeddings, the removal and reinsertion decoders sequentially select a node to remove and a position to reinsert it. Following NeuOpt~\cite{ma2023neuopt}, both decoders compute compatibility scores from a query $\bm{q}$ (graph or removed-node embedding), a candidate key $\bm{z}$, and historical feasibility context $\mathcal{H}$:}
\begin{equation}
\mathrm{Score}(\bm{q},\bm{z}\mid\mathcal{H}) = \langle W_{\mathrm{meta}}\mathcal{H}, \tanh(\bm{u}) \rangle,
\end{equation}
where $\bm{u} = W_Q\bm{q} + W_K\bm{z} + (W_Q'\bm{q})\odot(W_K'\bm{z})$, and $W_{\mathrm{meta}}$, $W_K$, $W_Q$, $W_K'$, $W_Q'$ are learnable weight matrices. {Here, $\mathcal{H}$ is an MLP encoding of the previous action, current feasibility indicator, and the empirical joint/conditional transition probabilities $P(A,B)$ and $P(B\!\mid\!A)$ ($A,B\!\in\!\{\mathcal{F},\mathcal{U}\}$) over the last $\kappa$ steps.} To maintain global connectivity in the search space, we intentionally discard feasibility masking and allow infeasible actions {(architecture details in Appendix~\ref{appendix:architecture})}.

 \addvspace{4.5pt} \noindent\textit{Removal Decoder.} To select a node for removal from the current solution, the decoder constructs specialized candidate representations. For each candidate node $v_i$, we concatenate its node embedding $\bm{h}_i$ with the analytic removal impact vector $\bm{f}^{-}_i$ (defined in Sec.~\ref{sec:awareness}) to form $\bm{z}^{\mathrm{-}}_i = [\bm{h}_i \Vert \bm{f}^{-}_i]$. Using the mean graph embedding $\bar{\bm{h}}=\text{Mean}(\bm{h}_i)$ as the query $\bm{q}^{-}$, the removal probability is:
\begin{equation}
P(v_i) = \operatorname{Softmax}_{i} \!\left( \lambda_{\mathrm{dec}} \cdot \mathrm{Score}({\bm{q}}^{\mathrm{-}}, \bm{z}^{\mathrm{-}}_i \mid \mathcal{H}) \right),
\end{equation}
where $\lambda_{\mathrm{dec}}>0$ controls the temperature of the softmax distribution. 

 \addvspace{4.5pt} \noindent\textit{Reinsertion Decoder.}
Given the removed customer $v_{r}$, the reinsertion decoder evaluates all candidate insertion positions without applying feasibility masks. The representation for inserting after node $v_j$ concatenates its local contextual embedding with the reinsertion impact vector, yielding $\bm{z}^{\mathrm{+}}_j = [\bm{h}_j \Vert \bm{f}^{+}_{j}]$. Taking the embedding of the removed node $\bm{h}_{r}$ as the query $\bm{q}^{\mathrm{+}}$, the reinsertion probability is:
\begin{equation}
P(v_j \mid v_r) = \operatorname{Softmax}_{j} \!\left( \alpha \cdot \mathrm{Score}(\bm{q}^{\mathrm{+}}, \bm{z}^{\mathrm{+}}_j \mid \mathcal{H}) \right).
\end{equation}

\subsection{Active Constraint-Impact Awareness}
\label{sec:awareness}

While the granular R\&R operator restricts the scope of the search operator, safely navigating the unmasked search space requires the policy to foresee the impacts of candidate actions prior to execution. Unlike L2C solvers, where the consequences of autoregressive decisions naturally unfold during construction, L2S operates on complete solutions, making the impact of any local edit highly dependent on the global routing topology. {Existing L2S methods such as DACT~\cite{ma2021dact} and NeuOpt~\cite{ma2023neuopt} encode static problem features and the current search state, but rely on passive, post-hoc evaluation, i.e., measuring constraint and objective changes only \textit{after} a move is executed.} 
To advance state representation, we introduce \emph{Active Constraint-Impact Awareness (ACIA)}. Rather than evaluating moves reactively, ACIA explicitly encodes the deterministic feasibility and cost impacts of each candidate move \textit{before} it is committed, enabling the policy to proactively navigate complex constraint landscapes. Specifically, we compute distinct analytic features {for removal and reinsertion}: the removal representation quantifies the effect of extracting a customer from its current route, while the reinsertion representation captures the impact of placing that customer at a candidate position. Both vectors {track deterministic shifts} in route cost, duration, vehicle load, temporal feasibility, and linehaul-backhaul precedence. {Unlike prior works such as partial-tour lookahead (MUSLA~\cite{chen2024lookingahead}) or preventative masking (PIP~\cite{bi2024complexvrp}), ACIA operates directly on complete tours, coupling explicit pre-move constraint assessment with unmasked exploration.}

 \addvspace{4.5pt} \noindent\textbf{Removal Impact Representation.} 
Removing node $v_i$ alters the local topology by replacing edges $(v_u,v_i)$ and $(v_i,v_w)$ with a direct edge $(v_u,v_w)$, as illustrated in Figure~\ref{fig:algo}. We capture the resulting shifts in the objective and constraints via the removal representation vector: $\bm{f}^{\mathrm{-}}_i = [\Delta c_i^{\mathrm{-}}, m^{\mathrm{L,-}}_i, m^{\mathrm{C,-}}_i, m^{\mathrm{B,-}}_i, \chi^{\mathrm{LB},-}_i, S^{\mathrm{-}}_i]$. For all constraint metrics $m$, positive values quantify the exact violation, whereas non-positive values indicate remaining slack. Letting $\tau_k$ and $\tau_k^-$ denote the original and post-removal routes respectively, $\bm{f}^{\mathrm{-}}_i$ includes:
\begin{itemize}[leftmargin=*, nosep]
    \item \textit{Objective increment:} $\Delta c_i^{\mathrm{-}} = d_{u,w} - (d_{u,i} + d_{i,w}) < 0$.
    \item \textit{Duration limit:} $m^{\mathrm{L,-}}_i = \mathcal{L}(\tau_k) + \Delta c_i^{\mathrm{-}} - \rho$.
    \item \textit{Capacity:} $m^{\mathrm{C,-}}_i = [\sum_{v_q\in\tau_k^-}\max(\hat{\delta}_q,0)]-1$.
    \item \textit{Backhaul:} $m^{\mathrm{B,-}}_i = -[\sum_{v_q\in\tau_k^-}\min(\hat{\delta}_q,0)] -1$.
    \item \textit{Precedence:} $\chi^{\mathrm{LB},-}_i = \mathbf{1}[\exists (p,q) \in \tau_k^- \times \tau_k^- : \delta_p < 0, \, p \prec q, \, \delta_q > 0]$.
    \item \textit{Forward time slack:} $S^{\mathrm{-}}_i = \max\left\{0, \min_{v_q\in\tau_k^{-,>i}}(l_q-t'_q)\right\}$, where $t'_q$ is the updated arrival time for downstream node $v_q \in \tau_k^{-,>i}$. $S_i^{-}$ is the maximum allowable delay without violating time windows.
\end{itemize}

 \addvspace{4.5pt} \noindent\textbf{Reinsertion Impact Representation.} 
Reinserting the previously removed node $v_r$ after node $v_j$ alters the local topology by replacing the edge $(v_j,v_z)$ with $(v_j,v_r)$ and $(v_r, v_z)$ (Figure~\ref{fig:algo}). We capture the resulting objective and constraint changes via the reinsertion representation: $\bm{f}^{\mathrm{+}}_{j} = [\Delta c_{j}^{\mathrm{+}}, m^{\mathrm{L,+}}_{j}, m^{\mathrm{C,+}}_{j}, m^{\mathrm{B,+}}_{j}, \chi^{\mathrm{LB,+}}_{j}, S^{\mathrm{+}}_{j}]$. For constraint metrics $m$, positive values quantify the exact violation magnitude, while non-positive values denote remaining slack. Given the original route $\tau_k$ and the post-reinsertion route $\tau_k^+$, $\bm{f}^{\mathrm{+}}_{j}$ includes:
\begin{itemize}[leftmargin=*, nosep]
    \item \textit{Objective increment:} $\Delta c_{j}^{\mathrm{+}}=d_{j,r}+d_{r,z}-d_{j,z} > 0$.
    \item \textit{Duration limit:} $m^{\mathrm{L,+}}_{j}=\mathcal{L}(\tau_k)+\Delta c_{j}^{\mathrm{+}}-\rho$.
    \item \textit{Capacity:} $m^{\mathrm{C,+}}_j = [\sum_{v_q\in\tau_k^+}\max(\hat{\delta}_q,0)]-1$.
    \item \textit{Backhaul:} $m^{\mathrm{B,+}}_j = -[\sum_{v_q\in\tau_k^+}\min(\hat{\delta}_q,0)] - 1$.
    \item \textit{Precedence:} $\chi^{\mathrm{LB,+}}_j = \mathbf{1}[\exists (p,q) \in \tau_k^+ \times \tau_k^+ : \delta_p < 0, \, p \prec q, \, \delta_q > 0]$.
    \item \textit{Forward time slack:} $S^{\mathrm{+}}_j = \max\left\{0, \min_{v_q\in\tau_k^{+,>j}}(l_q-t'_q)\right\}$, where $t'_q$ is the new arrival time for downstream node $v_q \in \tau_k^{+,>j}$. $S_j^{+}$ is the maximal allowable delay without violating time windows.
\end{itemize}

\section{Experiments}

We first evaluate our constraint-handling designs on the complex OVRPBLTW, and then assess MT-L2S on the 16 variants~\cite{berto2025routefinder}.

 \addvspace{4.5pt} \noindent\textbf{Experiment Setting.} 
Following~\cite{berto2025routefinder}, we dynamically generate training instances for 16 uniformly sampled VRP variants at $N=50$ and $N=100$. The fixed validation and test sets contain 128 and 1,000 instances per variant, respectively (Appendix~\ref{appendix:instance-generation}). Using a single NVIDIA RTX 5090 GPU and a 16-core Intel Xeon Gold 6459C CPU, training takes $\sim$30 hours for $N=50$ and 67 hours for $N=100$. 

 \addvspace{4.5pt} \noindent{\textbf{Training Protocol.}
MT-L2S shares a 3-layer Transformer encoder (128-dim embeddings, 4 heads, 512-dim FFN) between the actor and critic, trained via PPO (batch size 512; Adam learning rates $8\times10^{-5}$ and $2\times10^{-5}$) for 250 ($N=50$) or 400 ($N=100$) epochs with $\zeta=0.01$ (Sec.~\ref{exp:further_analysis}). At epoch $Z$, each trajectory executes $\lfloor Z/2\rfloor$ gradient-free warm-up steps before a 250-step trainable window with 5-step returns (full settings in Appendix~\ref{appendix: hypermeters}).}

 \addvspace{4.5pt} \noindent\textbf{Baselines.} 
We compare MT-L2S with the classical and neural baselines below, using the test dataset in \cite{berto2025routefinder}:
\begin{itemize}[leftmargin=*, nosep]
    \item \textbf{Classical Heuristics:} HGS-PyVRP~\cite{vidal2012hga} and OR-Tools~\cite{ortools}. Each instance is evaluated with time limits of 10 seconds for $N=50$ and 20 seconds for $N=100$ in parallel on 16 CPU cores, as in~\cite{berto2025routefinder}.
    \item \textbf{Neural Multi-task Solvers:}
    1) RouteFinder~\cite{berto2025routefinder} is a unified Transformer based solver for multiple VRP variants.
    2) CaDA~\cite{li2024cada} incorporates constraint prompts and dual attention for cross-problem generalization.
    3) MoSES~\cite{pan2025moses} extends existing {multi-task models} with adaptively combined LoRA experts.
    All baseline methods employ their authors' default configurations. For solvers with multiple variants, we report the best-performing version, i.e., RF-TE for RouteFinder and MoSES-CaDA for MoSES.
    \item {\textbf{MT-NeuOpt:} To adapt NeuOpt~\cite{ma2023neuopt} to multi-task routing, we train a single policy on the same 16-variant training distribution as MT-L2S while retaining its original hyperparameters, learned $k$-opt operator, and fixed violation thresholds, and evaluate it over 20,000 search steps per instance.}
\end{itemize}

 \addvspace{4.5pt} \noindent\textbf{Evaluation Metric.} 
We measure solution quality using the optimality gap: $\mathrm{Gap} = (\mathcal{L}-\mathcal{L}_{\mathrm{ref}})/\mathcal{L}_{\mathrm{ref}} \times 100\%$, where $\mathcal{L}$ and $\mathcal{L}_{\mathrm{ref}}$ denote the travel costs of the best solutions found by the evaluated method and the reference solver HGS-PyVRP, respectively.

 \addvspace{4.5pt} \noindent\textbf{Inference Strategy.}
At inference, we use the model's default greedy initialization for five augmented views and process them in parallel with D2A~\cite{ma2023neuopt}{, applying random distance-preserving coordinate transforms (swap, reflections, $90^\circ$-rotations) to each view and resampling them after $T_{\mathrm{D2A}}=10$ non-improving steps without resetting the route}. This is the initialization protocol used for the MT-L2S results in Table~\ref{tab:main} and Appendix~\ref{appendix:full-multitask-results}. The rollout horizon $T$ is measured per view, giving $5T$ parallel view-level policy evaluations per instance; the lowest-cost feasible incumbent across the five views is returned. We disable incumbent resets for VRP50 ($T_{\mathrm{reset}}=0$) and reset to the incumbent after 200 consecutive non-improving steps for VRP100 ($T_{\mathrm{reset}}=200$). 
We evaluate $T \in \{1\mathrm{k}, 5\mathrm{k}, 10\mathrm{k}, 20\mathrm{k}\}$, with runtimes ranging from 0.6 minute ($T=1\mathrm{k}, N=50$) to 23.3 minutes ($T=20\mathrm{k}, N=100$).

\subsection{Single-Task Results on OVRPBLTW}
\label{exp:single-task}

We first evaluate our method with our three proposed constraint handling mechanisms on the single-task benchmarks, including the simple TSP and highly constrained OVRPBLTW.

 \addvspace{4.5pt} \noindent\textbf{TSP Results}. We train our method on TSP50. Results show that it achieves optimality as LKH\cite{helsgaun2017lkh3} in just 500 training iterations.

\begin{table}[tb]
  \centering
  \caption{{Single-task results on OVRPBLTW50.}}
  \label{tab:single_task_results}
  \small
  \setlength{\tabcolsep}{4pt}
  \renewcommand{\arraystretch}{0.95}
  {\begin{tabular*}{\columnwidth}{@{\extracolsep{\fill}}lcccc@{}}
    \toprule
    \textbf{Metric} & \textbf{PyVRP} & \textbf{POMO}$^{\dagger}$ & \textbf{NeuOpt} & \textbf{Ours} \\
    \midrule
    Cost & 11.668 & 11.752 & 12.143 & 11.720 \\
    Gap  & --     & 0.718\% & 4.071\% & \textbf{0.450\%} \\
    \bottomrule
  \end{tabular*}}

  \vspace{2pt}
  \parbox{\columnwidth}{\footnotesize\raggedright{$^{\dagger}$\,POMO result is taken directly from RF-POMO~\cite{berto2025routefinder}, whereas NeuOpt is retrained following~\cite{bi2026towards} with its regularization reward retained.}}
\end{table}

 \addvspace{4.5pt} \noindent\textbf{OVRPBLTW Results}.  As shown in Table~\ref{tab:single_task_results}, {existing L2S methods NeuOpt perform} poorly on highly constrained problems, while our proposed method {outperforms constructive methods POMO}. We also provide a detailed analysis {of how these three constraint-handling mechanisms contribute in Section}~\ref{exp:further_analysis}.

\begin{figure}[tb]
    \centering
    \includegraphics[width=\linewidth]{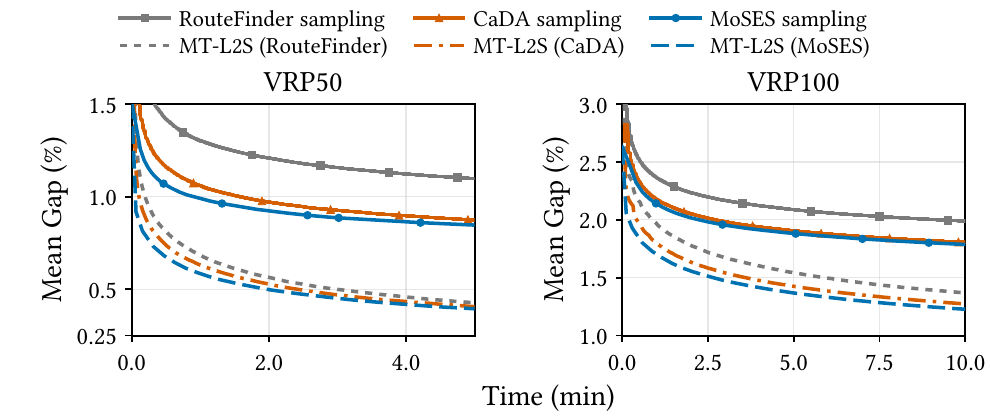}
    \caption{Search trajectories of {RouteFinder, CaDA, MoSES and MT-L2S} over 16 VRP50 (left) / 100 (right) variants.}
    \Description{A plot showing that MT-L2S initialized by RouteFinder, CaDA, or MoSES greedy solutions improves faster than continued sampling with each constructive model for both problem sizes.}
    \label{fig:matched-budget-efficiency}
\end{figure}

\begin{table*}[htbp]
\centering
\caption{Performance on all 16 VRP variants. MT-L2S uses its default greedy initialization, and its average-row gaps are macro-averages of the 16 per-variant gaps. Bold indicates the lowest gap among the six neural settings (RouteFinder, CaDA, MoSES, MT-NeuOpt and MT-L2S with $T\in\{1\mathrm{k},20\mathrm{k}\}$). Complete MT-L2S results for four rollout horizons appear in Appendix~\ref{appendix:full-multitask-results}.}
\label{tab:main}
\small
\setlength{\tabcolsep}{0pt}
\begin{tabular*}{\textwidth}{@{\extracolsep{\fill}}l cc cc cc cc cc cc cc cc@{}}
\toprule
\multicolumn{17}{c}{\textbf{$N=50$}} \\
\midrule
\textbf{Method}
& \multicolumn{2}{c}{\textbf{HGS-PyVRP}}
& \multicolumn{2}{c}{\textbf{OR-Tools}}
& \multicolumn{2}{c}{\textbf{RouteFinder}}
& \multicolumn{2}{c}{\textbf{CaDA}}
& \multicolumn{2}{c}{\textbf{MoSES}}
& \multicolumn{2}{c}{\textbf{MT-NeuOpt}}
& \multicolumn{4}{c}{\textbf{MT-L2S}} \\
\cmidrule(lr){2-3} \cmidrule(lr){4-5} \cmidrule(lr){6-7} \cmidrule(lr){8-9} \cmidrule(lr){10-11} \cmidrule(lr){12-13} \cmidrule(lr){14-17}
\textbf{Time}
& \multicolumn{2}{c}{10.4m}
& \multicolumn{2}{c}{10.4m}
& \multicolumn{2}{c}{1s}
& \multicolumn{2}{c}{2s}
& \multicolumn{2}{c}{3s}
& \multicolumn{2}{c}{16.6m ($T=20$k)}
& \multicolumn{2}{c}{0.6m ($T=1$k)}
& \multicolumn{2}{c}{12.6m ($T=20$k)} \\
\cmidrule(lr){2-3} \cmidrule(lr){4-5} \cmidrule(lr){6-7} \cmidrule(lr){8-9} \cmidrule(lr){10-11} \cmidrule(lr){12-13} \cmidrule(lr){14-15} \cmidrule(lr){16-17}
\textbf{Variant}
& \textbf{Cost} & \textbf{Gap} & \textbf{Cost} & \textbf{Gap}
& \textbf{Cost} & \textbf{Gap} & \textbf{Cost} & \textbf{Gap} & \textbf{Cost} & \textbf{Gap}
& \textbf{Cost} & \textbf{Gap}
& \textbf{Cost} & \textbf{Gap} & \textbf{Cost} & \textbf{Gap} \\
\midrule
CVRP       & 10.372 & * & 10.572 & 1.928\% & 10.499 & 1.224\% & 10.494 & 1.176\% & 10.462 & 0.868\% & 10.897 & 5.066\%  & 10.499 & 1.229\% & 10.397 & \textbf{0.237\%} \\
VRPTW      & 16.031 & * & 16.089 & 0.362\% & 16.364 & 2.077\% & 16.278 & 1.541\% & 16.262 & 1.441\% & 16.593 & 3.505\%  & 16.219 & 1.173\% & 16.083 & \textbf{0.327\%} \\
OVRP       & 6.507  & * & 6.553  & 0.707\% & 6.684  & 2.720\% & 6.670  & 2.505\% & 6.629  & 1.875\% & 7.295  & 12.103\% & 6.642  & 2.081\% & 6.540  & \textbf{0.505\%} \\
OVRPTW     & 10.510 & * & 10.519 & 0.086\% & 10.652 & 1.351\% & 10.613 & 0.980\% & 10.611 & 0.961\% & 10.778 & 2.554\%  & 10.589 & 0.748\% & 10.532 & \textbf{0.209\%} \\
VRPB       & 9.687  & * & 9.802  & 1.187\% & 9.977  & 2.994\% & 9.960  & 2.818\% & 9.904  & 2.240\% & 10.443 & 7.809\%  & 9.901  & 2.212\% & 9.736  & \textbf{0.510\%} \\
OVRPB      & 6.898  & * & 6.928  & 0.435\% & 7.071  & 2.508\% & 7.049  & 2.189\% & 7.034  & 1.972\% & 7.671  & 11.203\% & 7.069  & 2.474\% & 6.940  & \textbf{0.611\%} \\
VRPL       & 10.587 & * & 10.835 & 2.343\% & 10.737 & 1.417\% & 10.731 & 1.360\% & 10.704 & 1.105\% & 11.235 & 6.125\%  & 10.770 & 1.728\% & 10.657 & \textbf{0.664\%} \\
OVRPL      & 6.507  & * & 6.552  & 0.692\% & 6.686  & 2.751\% & 6.671  & 2.520\% & 6.629  & 1.875\% & 7.259  & 11.550\% & 6.604  & 1.487\% & 6.532  & \textbf{0.378\%} \\
VRPBL      & 10.186 & * & 10.331 & 1.424\% & 10.575 & 3.819\% & 10.543 & 3.505\% & 10.517 & 3.250\% & 11.472 & 12.629\% & 10.448 & 2.574\% & 10.262 & \textbf{0.743\%} \\
OVRPBL     & 6.899  & * & 6.927  & 0.406\% & 7.074  & 2.537\% & 7.051  & 2.203\% & 7.036  & 1.986\% & 7.602  & 10.190\% & 7.020  & 1.753\% & 6.930  & \textbf{0.451\%} \\
VRPBTW     & 18.292 & * & 18.366 & 0.405\% & 18.600 & 1.684\% & 18.500 & 1.137\% & 18.495 & 1.110\% & 20.486 & 11.993\% & 18.497 & 1.123\% & 18.354 & \textbf{0.337\%} \\
OVRPBTW    & 11.669 & * & 11.682 & 0.111\% & 11.805 & 1.165\% & 11.761 & 0.788\% & 11.760 & 0.780\% & 12.709 & 8.910\%  & 11.751 & 0.701\% & 11.693 & \textbf{0.205\%} \\
VRPLTW     & 16.356 & * & 16.441 & 0.520\% & 16.750 & 2.409\% & 16.669 & 1.914\% & 16.667 & 1.901\% & 17.369 & 6.192\%  & 16.593 & 1.446\% & 16.427 & \textbf{0.434\%} \\
OVRPLTW    & 10.510 & * & 10.522 & 0.114\% & 10.653 & 1.361\% & 10.613 & 0.980\% & 10.611 & 0.961\% & 10.783 & 2.598\%  & 10.578 & 0.645\% & 10.527 & \textbf{0.166\%} \\
VRPBLTW    & 18.361 & * & 18.422 & 0.332\% & 18.937 & 3.137\% & 18.848 & 2.652\% & 18.858 & 2.707\% & 21.128 & 15.073\% & 18.832 & 2.563\% & 18.665 & \textbf{1.655\%} \\
OVRPBLTW   & 11.668 & * & 11.681 & 0.111\% & 11.805 & 1.174\% & 11.760 & 0.788\% & 11.761 & 0.797\% & 12.790 & 9.615\%  & 11.745 & 0.662\% & 11.690 & \textbf{0.189\%} \\
\midrule
\textbf{Average} & 11.315 & * & 11.389 & 0.698\% & 11.554 & 2.145\% & 11.513 & 1.752\% & 11.496 & 1.602\% & 12.282 & 8.570\% & 11.485 & 1.537\% & 11.373 & \textbf{0.476\%} \\
\midrule
\addlinespace[4pt]
\multicolumn{17}{c}{\textbf{$N=100$}} \\
\midrule
\textbf{Method}
& \multicolumn{2}{c}{\textbf{HGS-PyVRP}}
& \multicolumn{2}{c}{\textbf{OR-Tools}}
& \multicolumn{2}{c}{\textbf{RouteFinder}}
& \multicolumn{2}{c}{\textbf{CaDA}}
& \multicolumn{2}{c}{\textbf{MoSES}}
& \multicolumn{2}{c}{\textbf{MT-NeuOpt}}
& \multicolumn{4}{c}{\textbf{MT-L2S}} \\
\cmidrule(lr){2-3} \cmidrule(lr){4-5} \cmidrule(lr){6-7} \cmidrule(lr){8-9} \cmidrule(lr){10-11} \cmidrule(lr){12-13} \cmidrule(lr){14-17}
\textbf{Time}
& \multicolumn{2}{c}{20.8m}
& \multicolumn{2}{c}{20.8m}
& \multicolumn{2}{c}{3s}
& \multicolumn{2}{c}{4s}
& \multicolumn{2}{c}{10s}
& \multicolumn{2}{c}{32.6m ($T=20$k)}
& \multicolumn{2}{c}{1.2m ($T=1$k)}
& \multicolumn{2}{c}{23.3m ($T=20$k)} \\
\cmidrule(lr){2-3} \cmidrule(lr){4-5} \cmidrule(lr){6-7} \cmidrule(lr){8-9} \cmidrule(lr){10-11} \cmidrule(lr){12-13} \cmidrule(lr){14-15} \cmidrule(lr){16-17}
\textbf{Variant}
& \textbf{Cost} & \textbf{Gap} & \textbf{Cost} & \textbf{Gap}
& \textbf{Cost} & \textbf{Gap} & \textbf{Cost} & \textbf{Gap} & \textbf{Cost} & \textbf{Gap}
& \textbf{Cost} & \textbf{Gap}
& \textbf{Cost} & \textbf{Gap} & \textbf{Cost} & \textbf{Gap} \\
\midrule
CVRP       & 15.628 & * & 16.280 & 4.172\% & 15.857 & 1.465\% & 15.831 & 1.299\% & 15.833 & 1.312\% & 20.181 & 29.132\% & 16.299 & 4.291\% & 15.819 & \textbf{1.224\%} \\
VRPTW      & 25.423 & * & 25.814 & 1.538\% & 26.234 & 3.190\% & 26.128 & 2.773\% & 26.032 & 2.395\% & 36.797 & 44.741\% & 26.644 & 4.802\% & 25.794 & \textbf{1.459\%} \\
OVRP       & 9.725  & * & 9.995  & 2.776\% & 10.121 & 4.072\% & 10.093 & 3.784\% & 10.084 & 3.692\% & 13.267 & 36.422\% & 10.412 & 7.068\% & 10.056 & \textbf{3.405\%} \\
OVRPTW     & 16.926 & * & 17.027 & 0.597\% & 17.326 & 2.363\% & 17.253 & 1.932\% & 17.217 & 1.719\% & 28.128 & 66.183\% & 17.501 & 3.399\% & 17.090 & \textbf{0.969\%} \\
VRPB       & 14.377 & * & 14.933 & 3.867\% & 14.942 & 3.930\% & 14.905 & 3.673\% & 14.901 & 3.645\% & 24.770 & 72.288\% & 15.344 & 6.729\% & 14.789 & \textbf{2.865\%} \\
OVRPB      & 10.335 & * & 10.577 & 2.342\% & 10.772 & 4.228\% & 10.724 & \textbf{3.764\%} & 10.726 & 3.783\% & 19.118 & 84.979\% & 11.236 & 8.715\% & 10.737 & 3.893\% \\
VRPL       & 15.766 & * & 16.466 & 4.440\% & 16.051 & 1.808\% & 16.062 & 1.877\% & 16.024 & \textbf{1.636\%} & 21.316 & 35.204\% & 16.512 & 4.732\% & 16.037 & 1.716\% \\
OVRPL      & 9.724  & * & 10.001 & 2.849\% & 10.121 & 4.083\% & 10.093 & 3.795\% & 10.081 & 3.671\% & 13.212 & 35.873\% & 10.312 & 6.051\% & 9.987  & \textbf{2.702\%} \\
VRPBL      & 14.779 & * & 15.426 & 4.378\% & 15.528 & 5.068\% & 15.481 & 4.750\% & 15.478 & 4.730\% & 23.888 & 61.638\% & 16.144 & 9.237\% & 15.396 & \textbf{4.175\%} \\
OVRPBL     & 10.335 & * & 10.582 & 2.390\% & 10.779 & 4.296\% & 10.723 & 3.754\% & 10.724 & 3.764\% & 18.513 & 79.129\% & 11.094 & 7.347\% & 10.652 & \textbf{3.071\%} \\
VRPBTW     & 29.467 & * & 29.945 & 1.622\% & 30.240 & 2.623\% & 30.131 & 2.253\% & 30.050 & 1.978\% & 44.514 & 51.064\% & 30.755 & 4.370\% & 29.847 & \textbf{1.289\%} \\
OVRPBTW    & 19.156 & * & 19.551 & 2.062\% & 19.551 & 2.062\% & 19.472 & 1.650\% & 19.441 & 1.488\% & 32.741 & 70.919\% & 19.842 & 3.580\% & 19.344 & \textbf{0.983\%} \\
VRPLTW     & 25.757 & * & 26.259 & 1.949\% & 26.691 & 3.626\% & 26.592 & 3.242\% & 26.493 & 2.857\% & 37.805 & 46.774\% & 27.102 & 5.222\% & 26.217 & \textbf{1.786\%} \\
OVRPLTW    & 16.926 & * & 17.023 & 0.573\% & 17.327 & 2.369\% & 17.255 & 1.944\% & 17.219 & 1.731\% & 28.002 & 65.436\% & 17.496 & 3.369\% & 17.090 & \textbf{0.971\%} \\
VRPBLTW    & 29.026 & * & 29.830 & 2.770\% & 30.688 & 5.726\% & 30.586 & 5.374\% & 30.510 & 5.113\% & 45.418 & 56.473\% & 31.226 & 7.580\% & 30.267 & \textbf{4.275\%} \\
OVRPBLTW   & 19.156 & * & 19.305 & 0.778\% & 19.551 & 2.062\% & 19.471 & 1.644\% & 19.440 & 1.483\% & 32.582 & 70.087\% & 19.859 & 3.668\% & 19.351 & \textbf{1.017\%} \\
\midrule
\textbf{Average} & 17.657 & * & 18.063 & 2.444\% & 18.236 & 3.311\% & 18.175 & 2.936\% & 18.141 & 2.742\% & 27.516 & 56.646\% & 18.611 & 5.635\% & 18.030 & \textbf{2.238\%} \\
\bottomrule
\end{tabular*}
\end{table*}

\subsection{Multi-Task Results on 16 VRP Variants}
\label{exp:multi-task}
Table~\ref{tab:main} details the performance across all 16 VRP variants (full results for extended horizons are in Appendix~\ref{appendix:full-multitask-results}). At $T=20\mathrm{k}$, MT-L2S achieves average gaps of $0.476\%$ on VRP50 and $2.238\%$ on VRP100, substantially outperforming both the strongest neural baseline, MoSES ($1.602\%$ and $2.742\%$), and the classical solver OR-Tools ($0.698\%$ and $2.444\%$). Comparing the $T=1\mathrm{k}$ and $20\mathrm{k}$ budgets confirms our core motivation: a single jointly trained model can seamlessly handle 16 diverse variants while effectively translating additional compute into superior solution quality. {Moreover, directly extending NeuOpt to multi-task setting causes severe performance degradation on CVRP50 (from $-0.054\%$ single-task to $5.066\%$ multi-task), whereas MT-L2S maintains a $0.237\%$ gap. Appendix~\ref{app:neuopt_analysis} further shows that this drop stems not merely from sample dilution, but from NeuOpt's sensitivity to different constraint types.}

 \addvspace{4.5pt} \noindent\textbf{Potential of Integration with Constructive Methods.} 
L2C and L2S offer complementary strengths: constructive solvers rapidly generate desirable solutions, whereas search-based methods excel at sustained improvement over extended search. We therefore explore integrating them by seeding MT-L2S with constructive solutions. Figure~\ref{fig:matched-budget-efficiency} compares two inference strategies under matched runtime budgets, starting from the same RouteFinder, CaDA, or MoSES greedy solution: drawing continued sampling using the constructive models versus refining that solution with MT-L2S. Across all three backbones, MT-L2S reduces the mean gap substantially faster than continued sampling, showing that additional compute for constructive methods is better allocated to iterative refinement than to sampling new solutions from scratch.

\begin{figure*}[t]
\centering
    \begin{minipage}[t]{0.24\textwidth}
        \centering\vspace{0pt}%
        \includegraphics[width=\linewidth]{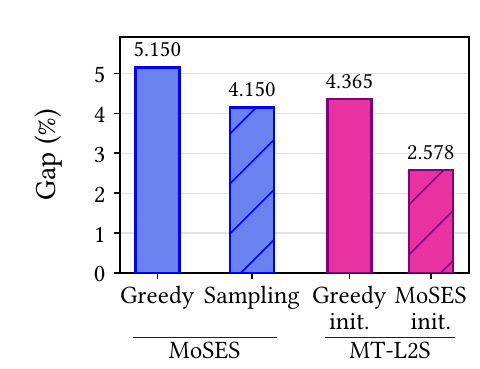}\par
        \caption{Generalization from $N=100$ to $N=200$.}
        \label{fig:n100-to-n200}
        \Description{A bar chart comparing four generalization gaps on N=200 instances.}
    \end{minipage}\hfill%
    \begin{minipage}[t]{0.495\textwidth}
        \centering\vspace{0pt}%
        \includegraphics[width=\linewidth]{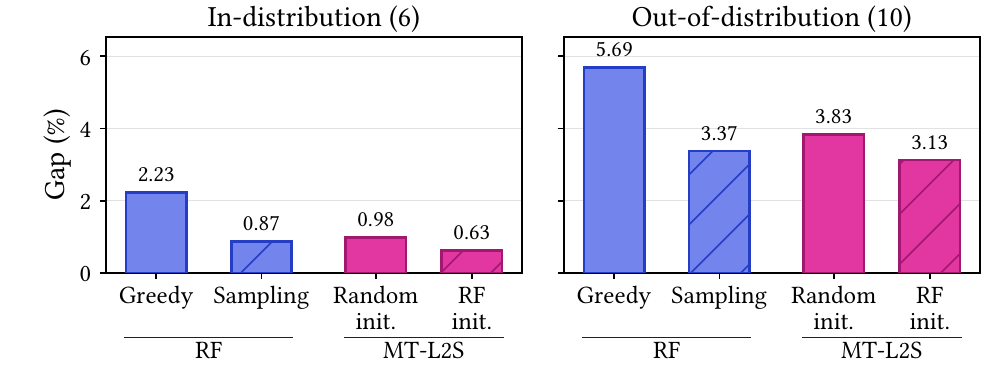}\par
        \caption{Mean gaps on the six VRP variants seen during training (left) and ten held-out constraint combinations (right).}
        \label{fig:held-out-combinations}
        \Description{Two side-by-side bar charts comparing RouteFinder and MT-L2S mean gaps on six in-distribution VRP variants and ten held-out constraint combinations.}
    \end{minipage}\hfill%
    \begin{minipage}[t]{0.24\textwidth}
        \centering\vspace{0pt}%
        \includegraphics[width=\linewidth]{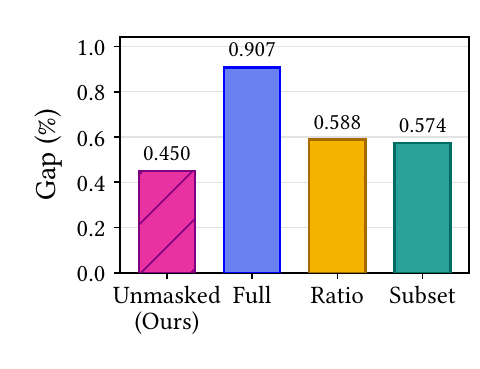}\par
        \caption{Effects of different masking schemes.}
        \label{fig:mask-schemes-ovrpbltw50}
        \Description{A bar chart comparing four feasibility masking schemes on OVRPBLTW50.}
    \end{minipage}
\end{figure*}

\addvspace{4.5pt} \noindent{\textbf{Generalization Across Instance Distributions.} We then test our cross-distribution generalization on clustered and mixed distributions defined in AMDKD~\cite{bi2022} at $N=50$
(detailed in Appendix~\ref{app:spatial_dist}}).
With $T=$20,000 improvement steps, MT-L2S achieves the lowest mean gap in both settings (Table~\ref{tab:distribution-generalization}), outperforming MoSES by 1.00\% and 1.19\% on clustered and mixed instances, respectively.

\addvspace{4.5pt} \noindent{\textbf{Generalization Across Instance Sizes.}}
To evaluate size generalization, we directly apply the model trained on $N=100$ to $N=200$ instances (generated via the \cite{berto2025routefinder} protocol) without further adaptation. Figure~\ref{fig:n100-to-n200} reports the mean optimality gaps, using PyVRP with a 40-second time limit as the reference. Seeded with the MoSES greedy solution, MT-L2S achieves a 2.58\% gap, improving upon its default greedy initialization by 1.79\% and strictly outperforming both MoSES inference strategies.

\addvspace{4.5pt} \noindent{\textbf{Generalization to Unseen Constraint Combinations.} Following MVMoE~\cite{zhou2024mvmoe}, we train RouteFinder (RF) and MT-L2S on the same six VRP variants and test without fine-tuning on the other ten (1,000 instances per variant at $N=50$). On these unseen tasks, 20,000 steps of MT-L2S search (default greedy initialization) achieve a 3.126\% mean gap to PyVRP, outperforming both RF greedy (5.689\%) and RF best-of-$k$ sampling (3.372\%); initializing MT-L2S with RF greedy similarly reaches 3.130\% (Figure~\ref{fig:held-out-combinations}).}

\subsection{Further Analysis}
\label{exp:further_analysis}

 \addvspace{4.5pt} \noindent\textbf{Effect of Feasibility Masking.} We compare four feasibility masking schemes: (1) \textit{unmasked}, which entirely removes feasibility masking; (2) \textit{Full}, the strict masking constraint adopted by most existing methods; (3) \textit{Ratio}, a stochastic partial mask where each infeasible candidate is masked with a 20\% probability; and (4) \textit{Subset}, a constraint-specific partial mask. For the Subset scheme, we evaluate all $2^4=16$ combinations of capacity, backhaul, time-window, and duration-limit masks, and select the best-performing combination on the validation set (backhaul and capacity) to retrain the model (detailed in Appendix~\ref{appendix:constraint-mask-screening}). 
All four variants are trained on OVRPBLTW50 for 250 epochs and evaluated using five D2A augmented views and $T=1000$ rollout steps.
As Figure~\ref{fig:mask-schemes-ovrpbltw50} illustrates, under matched training and inference settings, the unmasked variant achieves the lowest gap (0.450\%), outperforming the best screened subset mask (0.574\%). These results favor retaining infeasible candidates rather than pruning them from the action space.
{We further test mismatched training and inference masks. Applying a full mask at inference to our unmasked policy raises the gap from 0.450\% to 1.921\%, showing that the policy still relies on infeasible intermediate moves during inference. Conversely, removing the mask at inference from a fully masked policy causes performance to collapse (from 0.907\% to 75.401\%), as it never learns to handle infeasible actions on its own. Keeping search unmasked at both training and inference is therefore essential.}

\begin{figure}[t]
    \centering
    \begin{subfigure}[t]{0.485\linewidth}
        \centering
        \includegraphics[width=\linewidth]{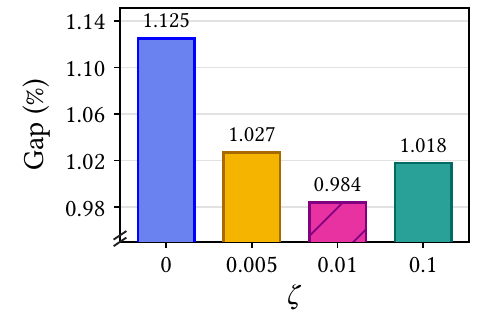}
        \caption{Adaptive threshold $\zeta$}
        \label{fig:zeta_sensitivity}
    \end{subfigure}\hfill%
    \begin{subfigure}[t]{0.485\linewidth}
        \centering
        \includegraphics[width=\linewidth]{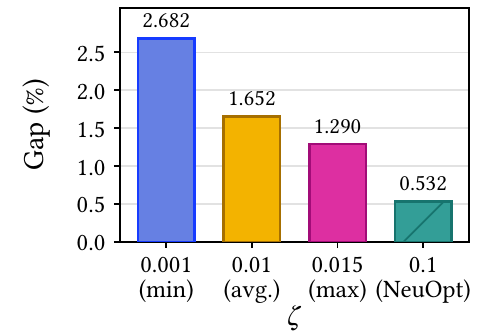}
        \caption{Fixed boundary $\epsilon$}
        \label{fig:neuopt_zeta_sensitivity}
    \end{subfigure}
    \caption{Ablation of different near-feasible region boundary.}
    \label{fig:near_feasible_sensitivity}
    \Description{Two bar charts comparing sensitivity to adaptive dimensionless threshold zeta and fixed boundary epsilon.}
\end{figure}

\addvspace{4.5pt} \noindent\textbf{Sensitivity of the Dimensionless Threshold.}
We evaluate the threshold parameter $\zeta$ on OVRPBLTW. Figure~\ref{fig:zeta_sensitivity} shows the validation gap is minimized at $\zeta=0.01$. This value optimally balances search: tighter boundaries ($\zeta < 0.01$) stifle exploration, while looser ones ($\zeta > 0.01$) misdirect the policy toward heavily violated states. Thus, we adopt $\zeta=0.01$ across all experiments.

\begin{figure}[t]
  \centering
  \includegraphics[width=\linewidth]{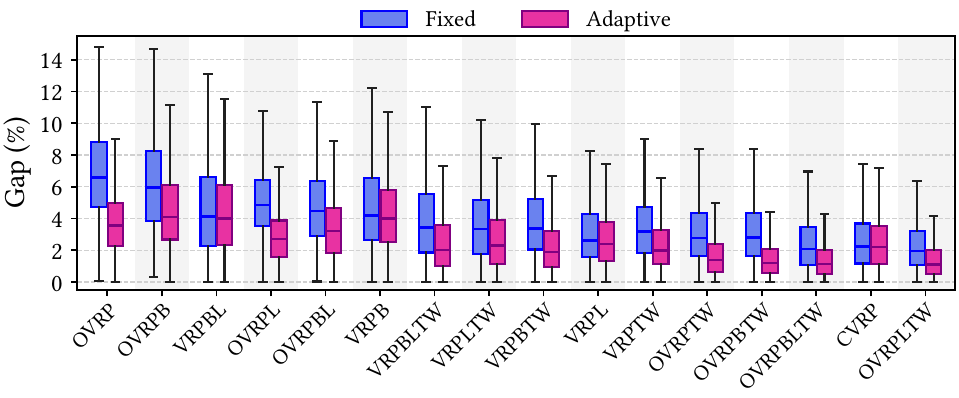}
  \caption{Fixed and adaptive test gaps across 16 VRP variants.}
  \Description{Grouped boxplots across 16 vehicle routing problem variants ordered along the horizontal axis from OVRP to OVRPLTW, with Gap (\%) on the vertical axis from 0 to above 14. For each variant, a blue box for Fixed is paired next to a magenta box for Adaptive. Across the 16 variants, overall gap levels decrease from left to right, and Adaptive consistently shows lower median lines, narrower boxes, and lower upper whiskers than Fixed.}
  \label{fig:test_gap_by_problem}
\end{figure}

\addvspace{4.5pt} \noindent{\textbf{Effect of Dimensionless Near-Feasible Region.}
We compare our design against NeuOpt's fixed thresholds~\cite{ma2023neuopt}
by mapping the adaptive boundaries observed along OVRPBLTW50 trajectories
to equivalent fixed values ($0.001$, $0.01$, and $0.015$ for min, mean,
and max) and evaluating them alongside NeuOpt's default setting
(Appendix~\ref{appendix:neuopt_epsilon},
Figure~\ref{fig:neuopt_zeta_sensitivity}).
Even when retrained with the best fixed threshold, replacing our
adaptive region increases the OVRPBLTW50 gap from $0.450\%$ to $0.532\%$.
Across all 16 variants (Figure~\ref{fig:test_gap_by_problem}),
{DNFR consistently achieves better performance, alleviating the imbalance induced by fixed
multi-constraint boundaries (Figure~\ref{fig:soft_infeasible}); validation convergence curves are further provided in Appendix~\ref{app:val_cost}.}}

\begin{table}[t]
  \centering
  \small
  \renewcommand{\arraystretch}{0.95}
  \caption{{Cross-distribution generalization results.}}
  \label{tab:distribution-generalization}
  \setlength{\tabcolsep}{4pt}
  \renewcommand\arraystretch{1.2}
  {
  \begin{tabular*}{\columnwidth}{@{\extracolsep{\fill}}lcccc@{}}
    \toprule
    \textbf{Distribution} & \textbf{RF-TE} & \textbf{CaDA} & \textbf{MoSES} & \textbf{MT-L2S} \\
    \midrule
    Clustered & 3.644\% & 2.765\% & 2.690\% & \textbf{1.690\%} \\
    Mixed     & 2.704\% & 2.238\% & 2.124\% & \textbf{0.936\%} \\
    \bottomrule
  \end{tabular*}}%
\end{table}

\addvspace{4.5pt} \noindent\textbf{Effect of Granular Remove-and-Reinsert Operator.}
We evaluate the proposed \emph{granular remove-and-reinsert operator} by using it to replace the $k$-opt operator in NeuOpt. This substitution substantially reduces the OVRPBLTW optimality gap from $4.071\%$ to $0.881\%$. We attribute this improvement to the route-reversal moves in $k$-opt, which easily violate the precedence requirements imposed by backhaul and disrupt feasibility under time window.

\addvspace{4.5pt} \noindent
\textbf{Effect of Active Constraint-Impact Awareness.}
We evaluate the proposed \emph{active constraint-impact awareness} mechanism on OVRPBLTW by enabling or disabling it in our method during training and inference. Disabling this mechanism increases the optimality gap from $0.450\%$ to $0.799\%$, demonstrating that it helps the policy better anticipate the consequences of selecting each candidate node in highly constrained problems.

\addvspace{4.5pt} \noindent\textbf{Sensitivity to Inference Seeds.}
As MT-L2S samples actions stochastically during search, we evaluate three inference seeds under the $T=20\mathrm{k}$ setting in Table~\ref{tab:main}. The 16-variant mean gap stays within 0.473\%-0.476\% on VRP50 and 2.238\%-2.240\% on VRP100, indicating  negligible sampling variance and consistent gains over MoSES.

 \addvspace{4.5pt} \noindent\textbf{Transferability of \emph{Active Constraint-Impact Awareness} to Other Constrained Problems.}
We further test whether {ACIA can transfer} beyond MT-L2S. We apply it to 1) a constructive TSPTW solver based on POMO~\cite{kwon2020pomo}, reducing the optimality gap {from 1.611\% to 0.783\% and the infeasible instance rate from 35.25\% to 9.88\%}, and 2) a neural JSSP improvement solver~\cite{zhang2024jssp}, {reducing the gap from 4.50 $\pm$ 1.01\% to 2.12 $\pm$ 0.20\%.} Our design therefore exhibits the potential to transfer across solver paradigms and domains.

\section{Conclusion}

In this work, we identify complex constraint handling as the fundamental bottleneck preventing L2S from serving as a unified multi-task routing solver. To dismantle L2S's topological, operational, and representational barriers, we introduce a systematic framework integrating a dimensionless near-feasible region, a granular remove-and-reinsert operator, and active constraint-impact awareness. By mastering constraint navigation, validated on the highly complex OVRPBLTW, our framework naturally scales into MT-L2S, {a pioneering step toward search-based routing foundation models that} consistently outperforms state-of-the-art neural baselines across 16 diverse VRP variants. While MT-L2S establishes a concrete step toward foundation models, iterative inference remains computationally demanding on larger instances. Future work will explore dynamic masking strategies and richer operators to further advance efficiency and scalability. Moreover, techniques based on large language model~\cite{zhang2026agentic,zhu2026simpleevol,zhang2026epicco,shi2026generalizable,yuan2026formuevo} and world model~\cite{zhang2026llm,xu2026dream} will also be investigated to further improve the solution quality.

\begin{acks}
This work was supported in part by the Guangdong Provincial Natural Science Foundation for Outstanding Youth Team Project (Grant No. 2024B1515040010), in part by National Natural Science Foundation of China (Grant No. 62676151), in part by Guangzhou Science and Technology Elite Talent Leading Program for Basic and Applied Basic Research (Grant No. SL2024A04J01361), in part by the Fundamental Research Funds for the Central Universities (Grant No. 2025ZYGXZR027).
We would like to thank the anonymous reviewers and (S)ACs of KDD for their 
service to the community.
\end{acks}

\newpage
\bibliographystyle{ACM-Reference-Format}
\bibliography{sample-base}

@article{Xin2021MDAM,
  title={Multi-Decoder Attention Model with Embedding Glimpse for Solving Vehicle Routing Problems},
  author={Liang Xin and Wen Song and Zhiguang Cao and Jie Zhang},
  journal={{AAAI} Conference on Artificial Intelligence},
  pages={12042--12049},
  year={2021}
}

@article{Kim2022SymNCO,
  title={Sym-NCO: Leveraging Symmetricity for Neural Combinatorial Optimization},
  author={Minsu Kim and Junyoung Park and Jinkyoo Park},
  journal={Advances in Neural Information Processing Systems},
  pages={1936--1949},
  year={2022}
}

@article{Hottung2024PolyNet,
  title={{PolyNet}: Learning Diverse Solution Strategies for Neural Combinatorial Optimization},
  author={Andr{\'e} Hottung and Mridul Mahajan and Kevin Tierney},
  journal={International Conference on Learning Representations},
  pages={80417--80435},
  year={2025}
}

@article{Xin2021StepWise,
  title={Step-Wise Deep Learning Models for Solving Routing Problems},
  author={Liang Xin and Wen Song and Zhiguang Cao and Jie Zhang},
  journal={IEEE Transactions on Industrial Informatics},
  volume={17},
  number={7},
  pages={4861--4871},
  year={2021}
}

@article{Luo2023HeavyDecoder,
  title={Neural Combinatorial Optimization with Heavy Decoder: Toward Large Scale Generalization},
  author={Fu Luo and Xi Lin and Fei Liu and Qingfu Zhang and Zhenkun Wang},
  journal={Advances in Neural Information Processing Systems},
  pages={8845--8864},
  year={2023}
}

@article{vinyals2015pointer,
  title={Pointer Networks},
  author={Vinyals, Oriol and Fortunato, Meire and Jaitly, Navdeep},
  journal={Advances in Neural Information Processing Systems},
  pages={2692--2700},
  year={2015}
}

@article{kwon2020pomo,
  title={{POMO}: Policy Optimization with Multiple Optima for Reinforcement Learning},
  author={Kwon, Yeong-Dae and Choo, Jinho and Kim, Byoungjip and Yoon, Iljoo and Gwon, Youngjune and Min, Seungjai},
  journal={Advances in Neural Information Processing Systems},
  pages={21188--21198},
  year={2020}
}

@article{zhang2024jssp,
  author={Zhang, Cong and Cao, Zhiguang and Song, Wen and Wu, Yaoxin and Zhang, Jie},
  title={Deep Reinforcement Learning Guided Improvement Heuristic for Job Shop Scheduling},
  journal={International Conference on Learning Representations},
  pages={45696--45716},
  year={2024}
}

@article{nazari2018rl_vrp,
  title={Reinforcement Learning for Solving the Vehicle Routing Problem},
  author={Nazari, MohammadReza and Oroojlooy, Afshin and Snyder, Lawrence V. and Tak{\'a}{\v{c}}, Martin},
  journal={Advances in Neural Information Processing Systems},
  pages={9861--9871},
  year={2018}
}

@article{ma2022n2s,
  title={Efficient Neural Neighborhood Search for Pickup and Delivery Problems},
  author={Ma, Yining and Li, Jingwen and Cao, Zhiguang and Song, Wen and Guo, Hongliang and Gong, Yuejiao and Chee, Yeow Meng},
  journal={International Joint Conference on Artificial Intelligence},
  pages={4776--4784},
  year={2022},
}

@article{costa2020learning2opt,
  title={Learning 2-opt Heuristics for the Traveling Salesman Problem via Deep Reinforcement Learning},
  author={da Costa, Paulo R. d. O. and Rhuggenaath, Jason and Zhang, Yingqian and Akcay, Alp},
  journal={Asian Conference on Machine Learning},
  pages={465--480},
  year={2020}
}

@article{ma2021dact,
  title={Learning to Iteratively Solve Routing Problems with Dual-Aspect Collaborative Transformer},
  author={Ma, Yining and Li, Jingwen and Cao, Zhiguang and Song, Wen and Zhang, Le and Chen, Zhenghua and Tang, Jing},
  journal={Advances in Neural Information Processing Systems},
  pages={11096--11107},
  year={2021}
}

@article{chen2019neurerewriter,
  title={Learning to Perform Local Rewriting for Combinatorial Optimization},
  author={Chen, Xinyun and Tian, Yuandong},
  journal={Advances in Neural Information Processing Systems},
  pages={6278--6289},
  year={2019}
}

@article{ma2023neuopt,
  title={Learning to Search Feasible and Infeasible Regions of Routing Problems with Flexible Neural k-Opt},
  author={Ma, Yining and Cao, Zhiguang and Chee, Yeow Meng},
  journal={Advances in Neural Information Processing Systems},
  pages={49555--49578},
  year={2023}
}

@article{hottung2020nlns,
  title={Neural Large Neighborhood Search for the Capacitated Vehicle Routing Problem},
  author={Hottung, Andr{\'e} and Tierney, Kevin},
  journal={European Conference on Artificial Intelligence},
  pages={443--450},
  year={2020},
}

@article{xin2021neurolkh,
  title={{NeuroLKH}: Combining Deep Learning Model with Lin-Kernighan-Helsgaun Heuristic for Solving the Traveling Salesman Problem},
  author={Xin, Liang and Song, Wen and Cao, Zhiguang and Zhang, Jie},
  journal={Advances in Neural Information Processing Systems},
  pages={7472--7483},
  year={2021}
}

@article{zhou2024mvmoe,
  title={{MVMoE}: Multi-Task Vehicle Routing Solver with Mixture-of-Experts},
  author={Zhou, Jianan and Cao, Zhiguang and Wu, Yaoxin and Song, Wen and Ma, Yining and Zhang, Jie and Xu, Chi},
  journal={International Conference on Machine Learning},
  pages={61804--61824},
  year={2024}
}

@article{liu2024multi,
  title={Multi-Task Learning for Routing Problem with Cross-Problem Zero-Shot Generalization},
  author={Liu, Fei and Lin, Xi and Wang, Zhenkun and Zhang, Qingfu and Tong, Xialiang and Yuan, Mingxuan},
  journal={{ACM} {SIGKDD} Conference on Knowledge Discovery and Data Mining},
  pages={1898--1908},
  year={2024},
}

@article{li2024cada,
  title={{CaDA}: Cross-Problem Routing Solver with Constraint-Aware Dual-Attention},
  author={Li, Han and Liu, Fei and Zheng, Zhi and Zhang, Yu and Wang, Zhenkun},
  journal={International Conference on Machine Learning},
  pages={35438--35456},
  year={2025}
}

@article{berto2025routefinder,
  title={{RouteFinder}: Towards Foundation Models for Vehicle Routing Problems},
  author={Berto, Federico and Hua, Chuanbo and {Gast Zepeda}, Nayeli and Hottung, Andr{\'e} and Wouda, Niels and Lan, Leon and Park, Junyoung and Tierney, Kevin and Park, Jinkyoo},
  journal={Transactions on Machine Learning Research},
  year={2025}
}

@article{wang2023efficient,
  title={Efficient Training of Multi-task Neural Solver for Combinatorial Optimization},
  author={Wang, Chenguang and Fu, Zhang-Hua and Lu, Pinyan and Yu, Tianshu},
  journal={Transactions on Machine Learning Research},
  year={2025}
}

@article{Hottung2022EAS,
  title={Efficient Active Search for Combinatorial Optimization Problems},
  author={Andr{\'e} Hottung and Yeong-Dae Kwon and Kevin Tierney},
  journal={International Conference on Learning Representations},
  year={2022},
}

@article{kool2019attention,
  title={Attention, Learn to Solve Routing Problems!},
  author={Kool, Wouter and van Hoof, Herke and Welling, Max},
  journal={International Conference on Learning Representations},
  year={2019},
}

@article{lu2020l2i,
  title={A Learning-based Iterative Method for Solving Vehicle Routing Problems},
  author={Lu, Hao and Zhang, Xingwen and Yang, Shuang},
  journal={International Conference on Learning Representations},
  year={2020},
}

@article{zhu2026simpleevol,
  title={{SimpleEvol}: An Agent-Loop Framework for {LLM}-Driven Automated Heuristic Design with Minimal Human Priors},
  author={Zhu, Jianghan and Zhang, Cong and Zhu, Rongjie and Zhang, Chi and Cao, Zhiguang},
  journal={Advances in Neural Information Processing Systems},
  year={2026},
}

@article{pan2025moses,
  title={Multi-Task Vehicle Routing Solver via Mixture of Specialized Experts under State-Decomposable {MDP}},
  author={Pan, Yuxin and Cao, Zhiguang and Gu, Chengyang and Liu, Liu and Zhao, Peilin and Chen, Yize and Lin, Fangzhen},
  journal={Advances in Neural Information Processing Systems},
  pages={36668--36711},
  year={2025}
}

@techreport{helsgaun2017lkh3,
  title={An Extension of the Lin-Kernighan-Helsgaun {TSP} Solver for Constrained Traveling Salesman and Vehicle Routing Problems},
  author={Helsgaun, Keld},
  institution={Roskilde University},
  year={2017}
}

@article{vidal2012hga,
  title={A Hybrid Genetic Algorithm for Multidepot and Periodic Vehicle Routing Problems},
  author={Vidal, Thibaut and Crainic, Teodor Gabriel and Gendreau, Michel and Lahrichi, Nadia and Rei, Walter},
  journal={Operations Research},
  volume={60},
  number={3},
  pages={611--624},
  year={2012}
}

@article{bi2026towards,
  title={Towards Efficient Constraint Handling in Neural Solvers for Routing Problems},
  author={Bi, Jieyi and Cao, Zhiguang and Zhou, Jianan and Song, Wen and Wu, Yaoxin and Zhang, Jie and Ma, Yining and Wu, Cathy},
  journal={International Conference on Learning Representations},
  pages={11907--11936},
  year={2026}
}

@misc{tang2022softvrp,
  title={Learning to Solve Soft-Constrained Vehicle Routing Problems with Lagrangian Relaxation},
  author={Tang, Qiaoyue and Kong, Yangzhe and Pan, Lemeng and Lee, Choonmeng},
  year={2022},
  eprint={2207.09860},
  archivePrefix={arXiv}
}

@article{chen2024lookingahead,
  title={Looking Ahead to Avoid Being Late: Solving Hard-Constrained Traveling Salesman Problem},
  author={Chen, Jingxiao and Gong, Ziqin and Chen, Lvda and Liu, Minghuan and Wang, Jun and Yu, Yong and Zhang, Weinan},
  journal={International Conference on Distributed Artificial Intelligence},
  year={2024},
}

@article{bi2024complexvrp,
  title={Learning to Handle Complex Constraints for Vehicle Routing Problems},
  author={Bi, Jieyi and Ma, Yining and Zhou, Jianan and Song, Wen and Cao, Zhiguang and Wu, Yaoxin and Zhang, Jie},
  journal={Advances in Neural Information Processing Systems},
  pages={93479--93509},
  year={2024}
}

@article{li2025lmask,
  title={{LMask}: Learn to Solve Constrained Routing Problems with Lazy Masking},
  author={Li, Tianyou and Zou, Haijun and Wu, Jiayuan and Wen, Zaiwen},
  journal={International Conference on Learning Representations},
  pages={106453--106483},
  year={2026}
}

@software{ortools,
  author={Perron, Laurent and Furnon, Vincent},
  title={{OR-Tools}},
  year={2023},
  url={https://developers.google.com/optimization}
}

@article{bi2022,
  author={Bi, Jieyi and Ma, Yining and Wang, Jiahai and Cao, Zhiguang and Chen, Jinbiao and Sun, Yuan and Chee, Yeow Meng},
  journal={Advances in Neural Information Processing Systems},
  pages={31226--31238},
  title={Learning Generalizable Models for Vehicle Routing Problems via Knowledge Distillation},
  year={2022}
}

@article{zhang2026agentic,
  title={An Agentic Framework with {LLMs} for Solving Complex Vehicle Routing Problems},
  author={Zhang, Ni and Cao, Zhiguang and Zhou, Jianan and Zhang, Cong and Ong, Yew-Soon},
  journal={International Conference on Learning Representations},
  pages={114166--114206},
  year={2026}
}

@article{yuan2026formuevo,
  title={{FormuEvo}: {LLM}-Guided Evolution for Discovering Solver-Efficient Mixed-Integer Programming Formulations},
  author={Yuan, Haofeng and Peng, Jianing and Bi, Jieyi and Zhang, Ni and Song, Shiji and Cao, Zhiguang},
  journal={Conference on Empirical Methods in Natural Language Processing},
  pages={5109--5135},
  year={2026},
}

@article{shi2026generalizable,
  author={Shi, Yiding and Zhou, Jianan and Song, Wen and Bi, Jieyi and Wu, Yaoxin and Cao, Zhiguang and Zhang, Jie},
  journal={International Conference on Learning Representations},
  title={Generalizable Heuristic Generation Through {LLMs} with Meta-Optimization},
  pages={119314--119349},
  year={2026}
}

@misc{zhang2026llm,
  title={{LLM}-Based Exogenous World Modeling for Dynamic Scheduling},
  author={Zhang, Ni and Yuan, Haofeng and Zhou, Jianan and Song, Shiji and Cao, Zhiguang},
  year={2026},
  eprint={2610.29308},
  archivePrefix={arXiv}
}

@misc{xu2026dream,
  title={{Dream-COP}: Guiding Algorithm Discovery for Combinatorial Optimization Problems in an Experience World},
  author={Xu, Kuan and Wang, Jianming and Zhang, Ni and Wu, Yaoxin and Wang, Yong and Cao, Zhiguang},
  year={2026},
  eprint={2610.36618},
  archivePrefix={arXiv}
}

@misc{zhang2026epicco,
  title={Automating Combinatorial Optimization Knowledge Transfer with {LLMs}},
  author={Zhang, Ni and Ma, Yining and Zheng, Han and Wu, Cathy and Cao, Zhiguang},
  year={2026},
  eprint={2612.21047},
  archivePrefix={arXiv}
}

\appendix

\section{Additional Experimental Settings}
\label{app:exp_settings}

\subsection{Hyperparameters}
\label{appendix: hypermeters}

Table~\ref{tab:hyperparams} summarizes the training, architectural, and inference hyperparameters of MT-L2S. At epoch $Z$, each trajectory executes $w_Z=\lfloor Z/2\rfloor$ gradient-free warm-up steps followed by $T_{\mathrm{train}}=250$ trainable steps, partitioned into $50$ five-step return blocks optimized for $3$ PPO passes each ($150$ passes/trajectory), with $10{,}240$ uniformly sampled instances per epoch. Experiments run on one NVIDIA RTX 5090 GPU (32\,GB; $\sim$13/25\,GB VRAM for $N=50/100$) and a 16-core Intel Xeon Gold 6459C CPU.

\begin{table}[ht]
\centering
\caption{Hyperparameter settings for MT-L2S.}
\label{tab:hyperparams}
\footnotesize
\setlength{\tabcolsep}{3pt}
\renewcommand{\arraystretch}{0.95}
\begin{tabular*}{\columnwidth}{@{\extracolsep{\fill}}lr@{}}
\toprule
\textbf{Parameter} & \textbf{Value} \\
\midrule
\multicolumn{2}{@{}l}{\textit{General}} \\
Dummy-node ratio $r_{\mathrm{pad}}$ ($N=50$ / $100$; App.~\ref{appendix:instance-generation}) & $0.7$ / $0.5$ \\
History window $\kappa$ / Random seed & $25$ / $6666$ \\
Initialization (train/val vs.\ test) & Random vs.\ Greedy \\
Reward weights $\alpha, \beta$ / DNFR threshold $\zeta$ & $0.05, 0.05$ / $0.01$ \\
GIRE regularization $c_1, c_2$ & $0.5, 2.5$ \\
\midrule
\multicolumn{2}{@{}l}{\textit{PPO Training}} \\
Training epochs ($N=50$ / $100$) & $250$ / $400$ \\
Batch size / Max grad norm & $512$ / $1.0$ \\
Adam lr (actor / critic) & $8\times 10^{-5}$ / $2\times 10^{-5}$ \\
LR decay / PPO clip $\epsilon_{\mathrm{clip}}$ / Discount $\gamma$ & $0.985$/ep. / $0.1$ / $0.999$ \\
\midrule
\multicolumn{2}{@{}l}{\textit{Architecture}} \\
Shared Transformer encoder & $3$ layers, $4$ heads, LayerNorm \\
Embed dim / FFN dim / Critic range & $128$ / $512$ / $6.0$ \\
\midrule
\multicolumn{2}{@{}l}{\textit{Inference}} \\
D2A $M$ / $T_{\mathrm{D2A}}$ (test) & $5$ / $10$ (train/val: $1$ / $0$) \\
Rollout horizon $T$ (per view) & $\{1\mathrm{k},5\mathrm{k},10\mathrm{k},20\mathrm{k}\}$ ($5T$ total) \\
Reset $T_{\mathrm{reset}}$ ($N=50$ / $100$) & $0$ / $200$ \\
\bottomrule
\end{tabular*}
\end{table}

\subsection{Calibrated Fixed Thresholds for VRP}
\label{appendix:neuopt_epsilon}

The fixed-region baseline follows NeuOpt~\cite{ma2023neuopt} and uses $\zeta$ to parameterize the per-constraint thresholds in Figure~\ref{fig:neuopt_zeta_sensitivity}:
\begin{itemize}[leftmargin=*, nosep]
    \item \textbf{Capacity:} $\epsilon^{C} = \zeta N (\bar{\delta} / C)$, with capacity $C$ and mean demand $\bar{\delta}$.
    \item \textbf{Backhaul:} Backhaul capacity violations are typically small, so we count only linehaul-after-backhaul precedence conflicts with $\epsilon^{B} = \lceil \zeta N_{\mathrm{bh}} \rceil + 1$, where $N_{\mathrm{bh}}$ is the number of backhaul customers.
    \item \textbf{Duration Limit:} $\epsilon^{L} = \zeta N (\bar{c} / \rho)$, where $\bar{c}$ is the mean edge cost.
    \item \textbf{Time Window:} $\epsilon^{\mathrm{TW}} = \zeta \bar{t}_{\mathrm{arr}}$, where $\bar{t}_{\mathrm{arr}} = \bar{t}_{\mathrm{travel}} + \bar{g}\frac{N-1}{N}$ with mean travel time $\bar{t}_{\mathrm{travel}}$ and mean service time $\bar{g}$.
\end{itemize}

\subsection{Network Architecture}
\label{appendix:architecture}

\addvspace{4.5pt} \noindent{\textbf{Encoder.}
Each node takes a 19-dimensional input comprising 8 static attributes ($x_i$, $y_i$, $\hat{\delta}_i$, $e_i$, $l_i$, $g_i$, $\rho$, and $\mathbb{I}^O$, with inactive entries zeroed), 5 dynamic route features $\bm{d}_i$ (linehaul and backhaul load excess, duration excess, forward time slack, and service end time), and 6 removal ACIA features $\bm{f}_i^{-}$ (Section~\ref{sec:awareness}, zeroed for dummy nodes), linearly projected to $d=128$. Following~\cite{ma2021dact}, 128-dimensional cyclic positional embeddings are projected per layer and per head to dimension 32; their dot products scaled by $1/\sqrt{32}$ directly form the attention biases $B_{\ell}$ without a fusion MLP. Three Transformer layers (4 heads, 512-unit GELU FFN, post-LayerNorm, no dropout) then produce the node embeddings $H^{(3)}=\{\bm{h}_i\}$.}

\addvspace{2pt} \addvspace{4.5pt} \noindent{\textbf{Decoders.}
A two-layer GELU MLP (36 hidden units) maps the 9-dimensional trajectory vector $\bm{c}_{\mathrm{traj}}$ to two 128-dimensional gating vectors $\bm{v}_{\mathrm{rm}}$ and $\bm{v}_{\mathrm{in}}$, serving as the stage-specific context gates in Section~\ref{sec:removal_insertion_operator}. Removal uses query $W_{\mathrm{init}}\bar{\bm{h}}+\bm{b}_{\mathrm{init}}$ and 139-dimensional keys $[\bm{h}_i \,\|\, \bm{d}_i \,\|\, \bm{f}_i^{-}]$; given the removed node $v_r$, reinsertion uses query $\bm{h}_r$ and 139-dimensional keys $[\bm{h}_j \,\|\, \bm{d}_j^{+} \,\|\, \bm{f}_j^{+}]$ computed with post-removal route features. Both stages apply separate scoring projections (Section~\ref{sec:removal_insertion_operator}) and clip logits via $6\tanh(\cdot)$ before softmax, masking only dummy nodes and the previously removed node during removal, and $v_r$ and its predecessor during reinsertion.}

\addvspace{2pt} \addvspace{4.5pt} \noindent{\textbf{Critic.}
The detached encoder output $H^{(3)}$ passes through one additional Transformer layer without positional bias. Node embeddings and the mean-pooled graph embedding are each linearly projected to dimension 64, summed per node, and aggregated via concatenated mean and max pooling into $\bm{g}\in\mathbb{R}^{128}$. Three 3-layer ReLU MLPs (hidden sizes 128 and 64) then estimate $V_{\mathrm{bf}}$, $V_{\mathrm{reg}}$, and $V_{\mathrm{nf}}$ from $(\bm{g}, \mathcal{L}(\bm{\tau}_{\mathrm{bf}}))$, $(\bm{g}, \mathcal{L}(\bm{\tau}_{\mathrm{bf}}), \bm{c}_{\mathrm{traj}})$, and $(\bm{g}, \mathcal{L}(\bm{\tau}_{\mathrm{nf}}))$, respectively.}

\subsection{Instance Generation}
\label{appendix:instance-generation}

Following Section~\ref{Preliminaries}, each instance is a complete Euclidean graph on $[0,1]^2$ with depot $v_0$, customers $v_1,\dots,v_N$, unit vehicle speed (travel time equals $d_{ij}=\lVert\bm{x}_i-\bm{x}_j\rVert_2$), and multi-hot vector $\bm{\mathbb{I}}=[\mathbb{I}^O,\mathbb{I}^B,\mathbb{I}^L,\mathbb{I}^{TW}]\in\{0,1\}^4$. During training, $\bm{\mathbb{I}}$ is sampled uniformly over all $16$ variants ($10{,}240$ instances/epoch); fixed validation and test splits contain $128$ and $1{,}000$ instances per variant, respectively, generated with seed $6666$ (restoring the external RNG state afterward). The open-route flag $\mathbb{I}^O$ does not alter geometry or sampling.
\begin{itemize}[leftmargin=*, nosep]
    \item \textbf{Geometry \& Demand:} Coordinates $\bm{x}_0,\dots,\bm{x}_N\sim\mathrm{Unif}[0,1]^2$; raw demands $\delta_i\sim\mathrm{Unif}\{1,\dots,10\}$ are normalized as $\hat{\delta}_i=\delta_i/C_N$ with $C_{50}=40$ and $C_{100}=50$ (depot demand $0$).
    \item \textbf{Backhaul ($\mathbb{I}^B=1$):} We uniformly negate the demand signs ($\delta_i,\hat{\delta}_i$) of $20\%$ of customers as backhaul nodes.
    \item \textbf{Duration Limit ($\mathbb{I}^L=1$):} With $d_{\max}=\max_{i\in[N]} d_{i0}$ and $\rho_{\min}=2d_{\max}+10^{-6}$, we sample $\rho\sim\mathrm{Unif}(\rho_{\min},\max\{2.8,\rho_{\min}\})$.
    \item \textbf{Time Windows ($\mathbb{I}^{TW}=1$):} The depot window is $[0,l_0]$ with $l_0=4.6$. Each customer draws $g_i\sim\mathrm{Unif}[0.15,0.18]$ and $\Delta_i\sim\mathrm{Unif}[0.18,0.20]$, with
    \begingroup
    \small
    \begin{align*}
    h_i^{\max} &= \frac{l_0 - g_i - \Delta_i}{d_{i0}} - 1, & u_i &\sim \mathrm{Unif}[0,1], \\
    e_i &= \bigl(1 + (h_i^{\max}-1)u_i\bigr)d_{i0}, & l_i &= e_i + \Delta_i.
    \end{align*}
    \endgroup
    Instances violating $e_i+g_i+\mathbb{I}_{\{\mathbb{I}^O=0\}}d_{i0}\le l_0+10^{-5}$ for any $i$ are resampled under the same $\bm{\mathbb{I}}$.
    \item \textbf{Dummy Padding:} We append $N'-N$ depot-located dummy nodes ($N'=\lceil N(1+r_{\mathrm{pad}})\rceil$, with dummy-node ratio $r_{\mathrm{pad}}=0.7$ for $N=50$ and $0.5$ for $N=100$) having zero demand/service time and window $[0,l_0]$; they affect neither feasibility nor cost.
\end{itemize}

\subsection{Clustered and Mixed Instance Distributions}
\label{app:spatial_dist}

In both layouts, cluster centers $\mu$ are drawn independently from $\mathrm{Unif}[0.2, 0.8]^2$, and points around $\mu$ are sampled independently and identically distributed from $\mathcal{N}(\mu, 0.07^2 I_2)$ (where $I_2$ denotes the $2\times 2$ identity matrix) with coordinates clipped to $[0, 1]^2$:
\begin{itemize}[leftmargin=*, nosep]
    \item \emph{Clustered:} Sample $3$ cluster centers and $17$ points around each; select $1$ of the $51$ points uniformly at random as the depot and treat the remaining $50$ as customers.
    \item \emph{Mixed:} Sample $1$ cluster center, select $25$ of the $50$ customers uniformly at random without replacement to sample around this center, and draw the remaining $25$ customers and the depot independently from $\mathrm{Unif}[0, 1]^2$.
\end{itemize}

\section{Additional Experimental Results}
\label{app:exp_results}

\subsection{Complete Results Across Search Budgets}
\label{appendix:full-multitask-results}

Table~\ref{tab:full-mtl2s-horizons} reports MT-L2S costs and optimality gaps for all $16$ VRP variants at $T\in\{1\mathrm{k},5\mathrm{k},10\mathrm{k},20\mathrm{k}\}$.

\begin{table*}[ht]
\centering
\scriptsize
\caption{Complete MT-L2S results across four rollout horizons on all 16 VRP variants (default greedy init.). All Gap values are in \% ($\downarrow$) relative to HGS-PyVRP; Average gaps are macro-averages.}
\label{tab:full-mtl2s-horizons}
\setlength{\tabcolsep}{2.6pt}
\renewcommand{\arraystretch}{1.02}
\resizebox{\textwidth}{!}{%
\begin{tabular}{@{}l @{\hspace{6pt}} r @{\hspace{5pt}} rr @{\hspace{4pt}} rr @{\hspace{4pt}} rr @{\hspace{4pt}} rr @{\hspace{10pt}} r @{\hspace{5pt}} rr @{\hspace{4pt}} rr @{\hspace{4pt}} rr @{\hspace{4pt}} rr@{}}
\toprule
& \multicolumn{9}{c}{\textbf{$N=50$}} & \multicolumn{9}{c}{\textbf{$N=100$}} \\
\cmidrule(lr){2-10} \cmidrule(lr){11-19}
\textbf{Variant} & \textbf{PyVRP}
& \multicolumn{2}{c}{$T=1\mathrm{k}$} & \multicolumn{2}{c}{$T=5\mathrm{k}$}
& \multicolumn{2}{c}{$T=10\mathrm{k}$} & \multicolumn{2}{c}{$T=20\mathrm{k}$}
& \textbf{PyVRP}
& \multicolumn{2}{c}{$T=1\mathrm{k}$} & \multicolumn{2}{c}{$T=5\mathrm{k}$}
& \multicolumn{2}{c}{$T=10\mathrm{k}$} & \multicolumn{2}{c}{$T=20\mathrm{k}$} \\
\cmidrule(lr){3-4} \cmidrule(lr){5-6} \cmidrule(lr){7-8} \cmidrule(lr){9-10}
\cmidrule(lr){12-13} \cmidrule(lr){14-15} \cmidrule(lr){16-17} \cmidrule(lr){18-19}
& Cost & Cost & Gap & Cost & Gap & Cost & Gap & Cost & Gap
& Cost & Cost & Gap & Cost & Gap & Cost & Gap & Cost & Gap \\
\midrule
CVRP     & 10.372 & 10.499 & 1.229 & 10.421 & 0.473 & 10.407 & 0.334 & 10.397 & 0.237 & 15.628 & 16.299 & 4.291 & 15.978 & 2.239 & 15.889 & 1.670 & 15.819 & 1.224 \\
\rowcolor{gray!7}
VRPTW    & 16.031 & 16.219 & 1.173 & 16.120 & 0.554 & 16.098 & 0.420 & 16.083 & 0.327 & 25.423 & 26.644 & 4.802 & 26.048 & 2.460 & 25.906 & 1.899 & 25.794 & 1.459 \\
OVRP     & 6.507  & 6.642  & 2.081 & 6.568  & 0.939 & 6.551  & 0.669 & 6.540  & 0.505 & 9.725  & 10.412 & 7.068 & 10.184 & 4.720 & 10.114 & 4.000 & 10.056 & 3.405 \\
\rowcolor{gray!7}
OVRPTW   & 10.510 & 10.589 & 0.748 & 10.547 & 0.349 & 10.538 & 0.266 & 10.532 & 0.209 & 16.926 & 17.501 & 3.399 & 17.209 & 1.673 & 17.138 & 1.251 & 17.090 & 0.969 \\
VRPB     & 9.687  & 9.901  & 2.212 & 9.780  & 0.958 & 9.753  & 0.684 & 9.736  & 0.510 & 14.377 & 15.344 & 6.729 & 14.971 & 4.132 & 14.868 & 3.415 & 14.789 & 2.865 \\
\rowcolor{gray!7}
OVRPB    & 6.898  & 7.069  & 2.474 & 6.972  & 1.068 & 6.953  & 0.796 & 6.940  & 0.611 & 10.335 & 11.236 & 8.715 & 10.894 & 5.407 & 10.805 & 4.547 & 10.737 & 3.893 \\
VRPL     & 10.587 & 10.770 & 1.728 & 10.691 & 0.978 & 10.671 & 0.797 & 10.657 & 0.664 & 15.766 & 16.512 & 4.732 & 16.203 & 2.774 & 16.113 & 2.202 & 16.037 & 1.716 \\
\rowcolor{gray!7}
OVRPL    & 6.507  & 6.604  & 1.487 & 6.552  & 0.691 & 6.540  & 0.509 & 6.532  & 0.378 & 9.724  & 10.312 & 6.051 & 10.100 & 3.869 & 10.037 & 3.218 & 9.987  & 2.702 \\
VRPBL    & 10.186 & 10.448 & 2.574 & 10.318 & 1.293 & 10.287 & 0.995 & 10.262 & 0.743 & 14.779 & 16.144 & 9.237 & 15.653 & 5.914 & 15.504 & 4.906 & 15.396 & 4.175 \\
\rowcolor{gray!7}
OVRPBL   & 6.899  & 7.020  & 1.753 & 6.954  & 0.798 & 6.939  & 0.580 & 6.930  & 0.451 & 10.335 & 11.094 & 7.347 & 10.798 & 4.478 & 10.714 & 3.665 & 10.652 & 3.071 \\
VRPBTW   & 18.292 & 18.497 & 1.123 & 18.393 & 0.551 & 18.370 & 0.428 & 18.354 & 0.337 & 29.467 & 30.755 & 4.370 & 30.127 & 2.241 & 29.971 & 1.709 & 29.847 & 1.289 \\
\rowcolor{gray!7}
OVRPBTW  & 11.669 & 11.751 & 0.701 & 11.709 & 0.340 & 11.700 & 0.266 & 11.693 & 0.205 & 19.156 & 19.842 & 3.580 & 19.481 & 1.698 & 19.402 & 1.286 & 19.344 & 0.983 \\
VRPLTW   & 16.356 & 16.593 & 1.446 & 16.474 & 0.723 & 16.446 & 0.553 & 16.427 & 0.434 & 25.757 & 27.102 & 5.222 & 26.509 & 2.919 & 26.342 & 2.272 & 26.217 & 1.786 \\
\rowcolor{gray!7}
OVRPLTW  & 10.510 & 10.578 & 0.645 & 10.539 & 0.278 & 10.533 & 0.216 & 10.527 & 0.166 & 16.926 & 17.496 & 3.369 & 17.212 & 1.688 & 17.140 & 1.263 & 17.090 & 0.971 \\
VRPBLTW  & 18.361 & 18.832 & 2.563 & 18.709 & 1.897 & 18.683 & 1.752 & 18.665 & 1.655 & 29.026 & 31.226 & 7.580 & 30.573 & 5.330 & 30.397 & 4.725 & 30.267 & 4.275 \\
\rowcolor{gray!7}
OVRPBLTW & 11.668 & 11.745 & 0.662 & 11.705 & 0.316 & 11.696 & 0.238 & 11.690 & 0.189 & 19.156 & 19.859 & 3.668 & 19.505 & 1.820 & 19.414 & 1.349 & 19.351 & 1.017 \\
\midrule
\rowcolor{gray!15}
\textbf{Average} & 11.315 & 11.485 & 1.537 & 11.403 & 0.763 & 11.385 & 0.594 & \textbf{11.373} & \textbf{0.476} & 17.657 & 18.611 & 5.635 & 18.215 & 3.335 & 18.110 & 2.711 & \textbf{18.030} & \textbf{2.238} \\
\bottomrule
\end{tabular}%
}
\end{table*}

\subsection{Diagnostic Analysis of Multi-Task NeuOpt}
\label{app:neuopt_analysis}

\begin{table}[t]
\centering
\caption{{CVRP50 mean per-instance gap (\%) vs.\ PyVRP of native MT-NeuOpt at Epoch~50 (16 tasks for Full; 8 tasks per leave-one-constraint-out subset).}}
\label{tab:neuopt_ablation}
\small
\begin{tabular}{lccccc}
\toprule
Setting & Full & w/o L & w/o O & w/o TW & w/o B \\
\midrule
CVRP50 Gap (\%) & 9.63 & \textbf{5.64} & 7.15 & 23.01 & 157.67 \\
\bottomrule
\end{tabular}
\end{table}

\begin{table}[!t]
  \centering
  \small
  \renewcommand{\arraystretch}{0.95}
  \setlength{\tabcolsep}{4pt}

  \caption{Preliminary validation costs for all 16 masking subsets ($\varnothing$: unmasked; lowest in bold).}
  \label{tab:constraint-mask-screening}

  \begin{tabular*}{\columnwidth}{@{\extracolsep{\fill}}lcccc@{}}
    \toprule
    \multirow{2}{*}{\textbf{Masked C/B}}
      & \multicolumn{4}{c}{\textbf{Masked TW/L}} \\
    \cmidrule(lr){2-5}
      & $\varnothing$ & TW & L & TW+L \\
    \midrule
    $\varnothing$ & 19.981 & 20.106 & 21.006 & 21.148 \\
    B             & 19.834 & 20.003 & 21.325 & 20.807 \\
    C             & 19.928 & 20.008 & 21.156 & 21.153 \\
    B+C           & \textbf{19.826} & 20.133 & 21.051 & 21.055 \\
    \bottomrule
  \end{tabular*}
\end{table}

{To examine whether MT-NeuOpt's CVRP50 degradation in Table~\ref{tab:main} ($5.066\%$ at $T=20\mathrm{k}$) can be explained purely by uniform sample dilution across 16 variants, we conduct a leave-one-constraint-out diagnostic. Excluding Distance Limit (\textbf{w/o L}), Open Route (\textbf{w/o O}), Time Window (\textbf{w/o TW}), or Backhaul (\textbf{w/o B}) from \textbf{Full} (16 variants; $6.25\%$ CVRP) yields four 8-variant subsets with doubled CVRP exposure ($12.5\%$ each). Evaluated on 1,000 CVRP50 instances ($T=1\mathrm{k}$, 5 D2A views; random tours $\approx 182\%$), Table~\ref{tab:neuopt_ablation} shows that doubling CVRP exposure does not uniformly improve performance: \textbf{w/o L} ($5.64\%$) and \textbf{w/o O} ($7.15\%$) progress faster than \textbf{Full} ($9.63\%$), whereas \textbf{w/o TW} ($23.01\%$) lags noticeably and \textbf{w/o B} ($157.67\%$) remains close to the random-tour plateau at epoch 50. These observations indicate that the degradation is not attributable to uniform sample dilution alone; rather, directly applying single-task NeuOpt to multi-task routing is highly sensitive to the active constraint mixture and prone to fragile optimization dynamics.}

\subsection{Constraint-Specific Masking Strategies}
\label{appendix:constraint-mask-screening}

To select a representative \textit{Subset} mask for Figure~\ref{fig:mask-schemes-ovrpbltw50}, we exhaustively screen all $2^4=16$ subsets of capacity (C), backhaul (B), time window (TW), and duration limit (L) under an identical preliminary training and validation protocol (Table~\ref{tab:constraint-mask-screening}). Masking B+C achieves the lowest preliminary validation cost (19.826 vs.\ 19.834 for B alone) and is therefore retrained under the full 250-epoch protocol for the main comparison (preliminary scores are used solely for selection). For the \textit{Ratio} baseline, each infeasible reinsertion action is masked independently with probability 0.2.

\subsection{Training Convergence under Different Near-Feasible Regions}
\label{app:val_cost}

\begin{figure}[htbp]
  \centering
  \includegraphics[width=0.63\linewidth]{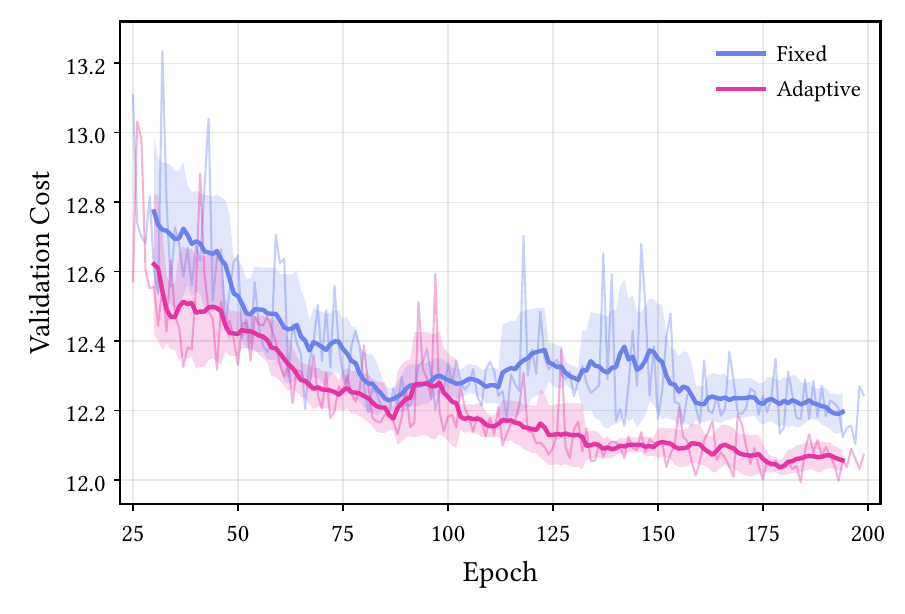}
  \caption{Validation costs under fixed and adaptive near-feasible regions during training.}
  \Description{Validation cost trajectories for Fixed (blue) and Adaptive (magenta). Faint lines show the original observations, solid lines represent moving averages, and shaded areas indicate local temporal variability. Adaptive generally achieves lower validation costs and exhibits smaller fluctuations during later training.}
  \label{fig:validatin_cost}
\end{figure}

Figure~\ref{fig:validatin_cost} compares the validation cost trajectories of the fixed-threshold and adaptive DNFR schemes over the first 200 training epochs. DNFR reaches lower validation costs earlier and exhibits smaller fluctuations during later training, indicating faster convergence and improved training stability.

\end{document}